\documentclass[twoside,10pt]{article}
\usepackage[preprint,nohyperref]{jmlr2e}
\usepackage[utf8]{inputenc}
\usepackage[T1]{fontenc}
\usepackage{booktabs}
\usepackage{amsfonts}
\usepackage{nicefrac}
\usepackage{microtype}
\usepackage{xcolor}

\usepackage{graphicx}
\usepackage{wrapfig}

\usepackage{amsmath}
\usepackage{amssymb}
\let\proof\relax

\usepackage{amsthm}

\newtheorem{lemma}{Lemma}

\newtheorem{proposition}{Proposition}
\usepackage{mathtools}
\usepackage{bm}
\usepackage{multirow}
\usepackage{array}
\usepackage{tabularx}
\usepackage{colortbl}
\usepackage{bigdelim}
\usepackage{rotating}
\usepackage{algorithm}
\usepackage{algorithmic}
\usepackage[colorlinks=false,allbordercolors={1 1 1}]{hyperref}

\makeatletter
\providecommand{\paragraphmark}[1]{}
\providecommand{\subparagraphmark}[1]{}
\makeatother

\definecolor{mColor1}{rgb}{0.95,0.95,0.95}

\newcommand\Ba{\bm{a}}
\newcommand\Bb{\bm{b}}

\newcommand\Bh{\bm{h}}
\newcommand\Bi{\bm{i}}

\newcommand\Bm{\bm{m}}

\newcommand\Bt{\bm{t}}

\newcommand\Bv{\bm{v}}
\newcommand\Bw{\bm{w}}
\newcommand\Bx{\bm{x}}
\newcommand\By{\bm{y}}

\newcommand\Bfraka{\bm{\mathfrak{a}}}

\newcommand\Bfrakh{\bm{\mathfrak{h}}}

\newcommand\Bfrakm{\bm{\mathfrak{m}}}

\newcommand\Bfrakw{\bm{\mathfrak{w}}}
\newcommand\Bfrakx{\bm{\mathfrak{x}}}
\newcommand\Bfraky{\bm{\mathfrak{y}}}

\newcommand\BA{\bm{A}}
\newcommand\BB{\bm{B}}
\newcommand\BC{\bm{C}}
\newcommand\BD{\bm{D}}
\newcommand\BE{\bm{E}}

\newcommand\BG{\bm{G}}
\newcommand\BH{\bm{H}}
\newcommand\BI{\bm{I}}

\newcommand\BM{\bm{M}}

\newcommand\BO{\bm{O}}
\newcommand\BP{\bm{P}}

\newcommand\BR{\bm{R}}
\newcommand\BS{\bm{S}}

\newcommand\BV{\bm{V}}
\newcommand\BW{\bm{W}}
\newcommand\BX{\bm{X}}
\newcommand\BY{\bm{Y}}
\newcommand\BZ{\bm{Z}}

\newcommand\Bbe{\bm{\beta}}

\newcommand\Bmu{\bm{\mu}}
\newcommand\Bnu{\bm{\nu}}

\newcommand\Bsi{\bm{\sigma}}

\newcommand\BLa{\bm{\Lambda}}
\newcommand\BPh{\bm{\Phi}}
\newcommand\BPs{\bm{\Psi}}
\newcommand\BSi{\bm{\Sigma}}

\newcommand\BXi{\bm{\Xi}}
\newcommand\BGa{\bm{\Gamma}}

\newcommand\bbR{\mathbb{R}}

\newcommand\Qcal{\mathcal{Q}}

\newcommand{\bbE}{\mathbb{E}}

\newcommand\Ncal{\mathcal{N}}
\newcommand\Fcal{\mathcal{F}}
\newcommand\Bzero{\mathbf{0}}
\newcommand\Bone{\mathbf{1}}

\newcommand\ECal{\boldsymbol{\mathcal{E}}}

\newcommand\TCal{\boldsymbol{\mathcal{T}}}

\newcommand\VCal{\boldsymbol{\mathcal{V}}}

\newcommand\XCal{\boldsymbol{\mathcal{X}}}

\newcommand\ZCal{\boldsymbol{\mathcal{Z}}}
\DeclareMathOperator{\diag}{diag}

\DeclareMathOperator{\KL}{KL}
\DeclareMathOperator{\tr}{tr}
\DeclareMathOperator{\Cov}{Cov}

\ShortHeadings{Generalized Tensor Factor Networks}{Bertolini and Clevert}
\firstpageno{1}

\begin{document}

\title{Generalized Tensor Factor Networks}

\author{\name Marco Bertolini$^{*}$ \email marco.bertolini@pfizer.com 
       \AND
        \name Djork-Arn\'e Clevert$^{*}$ \email djork-arne.clevert@pfizer.com\\
       \addr   Machine Learning Research\\ 
Pfizer Worldwide Research Development and Medical \\
Friedrichstra{\ss}e 110, 10117 Berlin, Germany}

\maketitle
\thispagestyle{plain}
\begingroup
\NoHyper
\renewcommand{\thefootnote}{*}
\footnotetext{The authors contributed equally.}
\endNoHyper
\endgroup

\begin{abstract}%   
Factor models explain data through a product of latent components, and with sparse factors each component selects a cluster of entries. 
For tensors of order $D \ge 3$, multi-dimensional clusters (polyclusters) arise from the sparse rank-one terms of a CANDECOMP/PARAFAC (CP) decomposition.
Existing sparse CP methods fit point estimates under a fixed noise model and need hand-set thresholds to read out cluster members.
We introduce Generalized Tensor Factor Networks (GTFNs), a class of probabilistic CP models with learnable and separable noise across modes, in which every mode has its own prior, posterior constraints, and is treated variationally. % or point-estimate treatment.
In the matrix case, GTFNs recover bilinear models such as Factor Analysis for Bicluster Acquisition and Rectified Factor Networks. 
We derive variational EM updates and a symmetry step that maximizes the evidence lower bound along the orbits of the likelihood symmetries. 
For matrices, this step is the closed-form solution of a Riccati equation over $\text{GL}(K)$. For tensors, it fixes the scale of the CP factors and significantly reduces the number of iterations.
With sparse priors and rectified posteriors, GTFNs extract polyclusters as the supports of the rank-one components. 
We demonstrate the effectiveness of our approach through experiments on synthetic datasets
of various sizes, complexities and dimensionalities. 
On synthetic count tensors of order three to five, GTFNs outperform all baselines. 
On a DNA-encoded library screen, 
they recover chemical series displaced by a competitive inhibitor.

\end{abstract}

\section{Introduction}

Many modern generative models can be formulated as a transport of probability mass between two arbitrary distributions, as made explicit by the framework of stochastic interpolants \citep{albergo2022building, albergo2023stochastic, albergo2023stochastic_data}. 
In diffusion models \citep{ho2020denoising, yang2023diffusion, luo2022understanding}, the transport between the data and a tractable prior distribution is described by a pair of forward and reverse-time stochastic differential equations (SDEs) \citep{song2020score, tang2024score}, and the model is trained by score matching \citep{hyvarinen2005estimation}. 
Flow matching \citep{lipman2022flow, liu2023flow}, instead, learns the velocity field of an ordinary differential equation (ODE) that drives the probability flow directly.
Schr\"odinger Bridges \citep{de2021diffusion, vargas2021solving, shi2023diffusion}
generalize diffusion processes between arbitrary distributions as an entropy-regularized form of optimal transport (OT) \citep{bonnemain2020schrodinger, mallasto2022entropy, benamou2000computational}.
The connection extends to diffusion models on joint spaces, as recently formalized by \cite{bertolini2026dataregularizedentropicoptimaltransport}.

In both cases, the noising of the data is an auxiliary process, whose only purpose is to let the model learn the transport between the two distributions. 
The data distribution itself is treated as noiseless: the model is asked to reproduce every training sample, including its noise. 
This is the right objective if the goal is to generate or interpolate between samples. 
It is less suited, however, if the generative model is meant to extract interpretable structure from the data, in the way an autoencoder learns a low-dimensional representation through the reconstruction task \cite{winter2022unsupervised, bertolini2024enhancing}. 
A model that has to ``explain everything'' cannot separate signal from noise, and it weights every sample and every feature equally. %, regardless of how reliable they are.
Classical latent-variable models make this separation explicit. 
They write each observation as the sum of a component generated by a small number of latent factors, and a noise part. % , whose variances are learned together with the structure. 
The posterior over the factors then describes which structure is present in each observation, while the learned noise accounts for the variance not explained by the modeling assumption.

Many clustering algorithms can be read as inference in a generative factor model.
The simplest example is perhaps $K$-means \citep{MacQueen:67,Lloyd:82}. 
Consider a mixture of $K$ isotropic Gaussians with centers $\Bw_k\in\bbR^F$ and a shared variance $\sigma^2$, from which each observation $\Bv_n$ is drawn by first selecting a component,
\begin{align}
\label{eq:intro_gmm}
z_n &\sim \mathrm{Cat}(\pi_1,\dots,\pi_K)~,  &\Bv_n &\mid z_n = k \;\sim\; \mathcal{N}\big(\Bw_k,\ \sigma^2 \BI\big)~.
\end{align}
The EM algorithm \citep{Dempster:77} for \eqref{eq:intro_gmm} alternates between the posteriors, $p(z_n = k \mid \Bv_n) \propto \pi_k \exp\big(-\|\Bv_n - \Bw_k\|^2 / 2\sigma^2\big)$, and the update of each center to the posterior-weighted mean of the data. 
In the limit $\sigma^2 \to 0$ the softmax becomes an argmax, and each observation is assigned to its nearest center \citep{Celeux:92,Kearns:97,Kulis:12}.

Biclustering groups rows and columns of a matrix jointly, e.g.\ genes that are co-regulated in a subset of samples \citep{Madeira:04}. 
A factor model writes the data matrix $\BV\in\bbR^{N\times F}$ as
\begin{align}
\label{eq:intro_factor}
\BV = \BH\BW^\top + \BE ~,
\end{align}
with codes $\BH\in\bbR^{N\times K}$, loadings $\BW\in\bbR^{F\times K}$ and Gaussian noise $\BE$.
In this language, $K$-means is the special case of one-hot codes. 
If the columns of $\BH$ and $\BW$ are sparse, their non-zero entries select a set of rows and columns, i.e., a bicluster. 
FABIA \citep{Hochreiter:10} places Laplace priors on codes and loadings, infers the codes variationally and point-estimates the loadings; as Laplace posterior means are not exactly zero, biclusters are read out by thresholding. 
Rectified factor networks \citep[RFNs,][]{Clevert:15nips} keep a Gaussian code prior but constrain the posterior means to be non-negative and normalized \citep{Ganchev:10}, which sets many codes exactly to zero; on the FABIA benchmark, RFNs outperform FABIA \citep{Clevert:17bioinfo}. 
Both approaches, however, treat codes and loadings asymmetrically a priori and model the noise along one mode only, and are restricted to matrices.

Many datasets have more than two modes, such as gene--sample--time measurements, or the sequencing read counts from affinity selections of DNA-encoded libraries (DELs), whose compounds are indexed by one building block per synthesis step. 
The natural generalization of a bicluster is a polycluster, i.e.\ a subtensor defined by one subset of indices per mode. 
Triclustering algorithms such as $\delta$-TRIMAX search for these subtensors greedily \citep{Bhar:13,Henriques:18}, while tensor block models partition each mode into disjoint groups and thus exclude overlaps \citep{Wang:19}. 
The CANDECOMP/PARAFAC (CP) decomposition \citep{Harshman:70,Carroll:70,Kolda:09} approximates a tensor $\VCal\in\bbR^{N_1\times\dots\times N_D}$ by a sum of rank-one terms,
\begin{align}
\label{eq:intro_cp}
\VCal \approx \sum_{k=1}^{K} \Bfraka^{(1)}_k\circ\dots\circ\Bfraka^{(D)}_k~,
\end{align}
and, with sparse factors, every rank-one term (recall that an outer product of rank-one tensors is itself a rank-one tensor) is a polycluster. 
Sparse CP \citep{Papalexakis:13} and, for counts, CP-APR \citep{Chi:12} fit \eqref{eq:intro_cp} by point estimation, which leaves three problems open. 
Least squares implicitly assumes one shared variance, and the Poisson likelihood ties the variance to the mean, so the model cannot learn that some entries are noisier than others.
The factors carry no uncertainty, so a hand-set threshold must separate the members of a polycluster from the background. 
And the scale of each term can be moved freely between modes, $\Bfraka^{(d)}_k\to c_d\,\Bfraka^{(d)}_k$ with $\prod_d c_d=1$, which mode-wise sparsity  penalties, necessary for 
polyclustering extraction, are not invariant under it.

In this work, we build upon this construction and we introduce Generalized Tensor Factor Networks (GTFNs), which turn \eqref{eq:intro_cp} into a probabilistic factor model. 
First, the noise is explicit and learned,
\begin{align}
\label{eq:intro_gtfn}
\VCal &= \sum_{k=1}^{K} \Bfraka^{(1)}_k\circ\dots\circ\Bfraka^{(D)}_k + \ECal~, &e_{\Bi}&\sim\Ncal\Big(0,\prod_{d=1}^{D}\psi^{(d)}_{i_d}\Big)~,
\end{align}
with one variance per slice of every mode, so the model learns which samples and features are noisier and down-weights them. 
Second, the factors of every mode have their own prior and posterior constraints and can be inferred variationally, 
which provides a principled measure of uncertainty for each factor, 
which can be used as an adaptive threshold criterion to decide which entries vanish.
Third, the free rescalings of the factors are fixed by maximizing the evidence lower bound over them. 
For $D=2$, GTFNs contain factor analysis, probabilistic PCA \citep{Tipping:99}, FABIA and RFNs, as well as fully variational models that treat codes and loadings on an equal footing.

Specifically, our contributions are the following.
\begin{itemize}
\item We derive variational EM updates for GTFNs with separable noise in every mode, including an exact solution of the non-negativity constraints on the posterior means.
\item We introduce a symmetry step that moves the variational distribution to the ELBO maximum along the orbits of the likelihood symmetries, generalizing parameter-expanded EM \citep{Liu:98,Qi:07,Luttinen:10}. 
For matrices, the symmetries are the full group $GL(K)$ of invertible mixings of the components. For Gaussian priors, the step is the closed-form solution of an algebraic Riccati equation, and it recovers PX-EM for factor analysis and an ELBO-consistent version of the RFN normalization as special cases. 
For $D\geq3$, only the rescalings of the components remain, and the step fixes the scale ambiguity of the CP factors. 
In our experiments, it reduces the median number of EM iterations from over $1{,}000$ to about $40$.
\item For polyclustering, we introduce whitened priors, which make the model equivariant under rescaling of the data, and a shifted rectification, which sets an entry to zero unless it exceeds a multiple of its posterior standard deviation. Polyclusters are then read out as the exact supports of the rank-one components, without any thresholding or post-processing.
\item On synthetic count tensors of order three to five, which mimic affinity selections of combinatorial libraries, GTFNs recover the planted polyclusters nearly perfectly in 3D and 5D, and outperform CP-ALS, sparse CP, CP-APR, Tucker-3 \citep{Tucker:66} and $\delta$-TRIMAX in every setting.
\item On a real DEL screen against PGK2, GTFNs isolate chemical series whose binding is displaced by an active-site competitor.
\end{itemize}

\section{Generalized Factor Networks}

We begin with matrices ($D=2$). Treating both factor matrices variationally extends the models in the introduction and provides the building block for the tensor case, where each mode update can be written as a matrix problem.

We use bold uppercase letters for matrices and plain lowercase letters for scalar entries. For $\BA\in\bbR^{M\times N}$, $\Bfraka_k\in\bbR^M$ is column $k$, $\Ba_i\in\bbR^N$ is row $i$ written as a column vector, and $a_{ik}$ is the entry at row $i$ and column $k$.

\subsection{The Generative Model}

Let $\BV \in \bbR^{N \times F}$ be the observation matrix. Our model choice is a noisy bilinear factorization
\begin{align}
\label{eq:2dmodel}
\BV &= \BH \BW^\top + \BE~,
\end{align}
where $\BH \in \bbR^{N \times K}$ (in the literature these are often referred to as codes or factors) 
and $\BW \in \bbR^{F \times K}$ (these are referred to as loadings). 
The noise matrix $\BE$ follows a matrix normal distribution with row covariance $\BPh=\diag(\phi_1,\dots,\phi_N)$ and column covariance $\BPs=\diag(\psi_1,\dots,\psi_F)$,
\begin{align}
\BE&=\BPh^{1/2}\BZ\BPs^{1/2}~, &z_{ij}&\sim\Ncal(0,1)~, \label{eq:noise_matrix}
\end{align}
or elementwise $e_{ij}\sim\Ncal(0,\phi_i\psi_j)$. 
The model \eqref{eq:2dmodel} can also be written as a sum of outer products,
\begin{align}
\BV &= \sum_{k=1}^{K} \Bfrakh_k \circ \Bfrakw_k + \BE~,
\end{align}
where $\Bfrakh_k\in\bbR^N$ and $\Bfrakw_k\in\bbR^F$ are the $k$-th columns of $\BH$ and $\BW$, respectively, while $\Bh_i\in\bbR^K$ and $\Bw_j\in\bbR^K$ denote their (transposed) rows. This specifies the
likelihood of the generative model to be
\begin{align}
       \label{eq:likelihood}
       p(\BV|\BH,\BW) = \prod_{i,j} (2\pi\psi_j\phi_i)^{-\frac{1}{2}}
    \exp\left[-\frac{\bigl(v_{ij} - \sum_{k=1}^{K} h_{ik} w_{jk}\bigr)^2}{2\psi_j\phi_i}\right]~.
\end{align}
Since we want to construct a generative model, we assume that we have prior distributions $p(\BH)$ and $p(\BW)$ over the latent factors,
and the full generative model is $p(\BV, \BH, \BW) = p(\BV|\BH,\BW) p(\BH) p(\BW)$.

Note that with this formulation the model is invariant under $\BV\leftrightarrow\BV^\top$, $\BH\leftrightarrow\BW$, $\BPs\leftrightarrow\BPh$, $N\leftrightarrow F$.

\subsection{Variational Inference}

We introduce a variational distribution $Q(\BH,\BW)$ to approximate the true posterior $p(\BH,\BW \mid \BV)$, 
and our optimization problem amounts to maximizing the ELBO
\begin{align}
       \label{eq:elbo}
       \Fcal[Q] &= \mathbb{E}_Q\left[\ln p(\BV \mid \BH,\BW)\right]
       - \KL\left(Q(\BH,\BW) \| p(\BH)p(\BW)\right) \nonumber \\
       &= \ln p(\BV) - \KL\left(Q(\BH,\BW) \| p(\BH,\BW \mid \BV)\right)~. 
\end{align}
In this section we will derive the variational updates for the latent factors $\BH$ and $\BW$ and for the noise parameters $\BPh$ and $\BPs$.
Given the model bilinearity in the latent factors, we assume that the variational distribution also factorizes 
$Q(\BH,\BW) = Q(\BH) Q(\BW)$, and thus
\begin{align}
       \label{eq:elbo_factorized}
    \Fcal[Q]&=\mathbb{E}_{Q(\BH)Q(\BW)}\left[\ln p(\BV, \BH,\BW)\right]
    - \mathbb{E}_{Q(\BH)}\left[\ln Q(\BH)\right] - \mathbb{E}_{Q(\BW)}\left[\ln Q(\BW)\right]~.
\end{align}

\subsubsection{E-step for the latent factors}
From \eqref{eq:elbo_factorized} it follows that stationary solutions for each factor are given by
\begin{align}
       \label{eq:variational_updatesH}
    \ln Q^\star(\BH) &= \mathbb{E}_{Q(\BW)}\left[\ln p(\BV, \BH, \BW)\right] + \text{const}(\BH)~, \\
    \label{eq:variational_updatesW}
    \ln Q^\star(\BW) &= \mathbb{E}_{Q(\BH)}\left[\ln p(\BV, \BH, \BW)\right] + \text{const}(\BW)~,
\end{align}
where for each block the update is derived by considering the other block as fixed. 
Let us focus next on the update for $\BH$ for the sake of definiteness. The update for $\BW$ follows analogously.
We assume that both priors factorize, i.e., 
$p(\BH)=\prod_i p(\Bh_i)$ and $p(\BW)=\prod_j p(\Bw_j)$. Under this assumption we denote the expectation values
\begin{align}
\Bmu_i^{(\Bh)} &\equiv  \mathbb{E}_{Q(\BH)}[\Bh_i]~ ,  &\BM^{(\Bh)} &\equiv \mathbb{E}_{Q(\BH)}[\BH]~,  &\BSi_i^{(\Bh)} &\equiv \Cov_{Q(\BH)}(\Bh_i)~, \nonumber\\
\Bmu_j^{(\Bw)} &\equiv  \mathbb{E}_{Q(\BW)}[\Bw_j]~ ,  &\BM^{(\Bw)} &\equiv \mathbb{E}_{Q(\BW)}[\BW]~,  &\BSi_j^{(\Bw)} &\equiv \Cov_{Q(\BW)}(\Bw_j)~.
\end{align}   
Plugging in the expression for the likelihood \eqref{eq:likelihood} into \eqref{eq:variational_updatesH}, and assuming that the prior
factorizes $p(\BH)=\prod_i p(\Bh_i)$ we obtain
\begin{align}
    \ln Q^\star(\Bh_i) % &= \mathbb{E}_{Q(\BW)}\left[-\frac{1}{2}( \BW \Bh_i )^\top (\phi_i\BPs)^{-1} \BW \Bh_i
    &= -\frac{1}{2} \Bh_i^\top \mathbb{E}_{Q(\BW)}\left[\BW^\top (\phi_i\BPs)^{-1} \BW\right] \Bh_i
    + \Bh_i^\top \mathbb{E}_{Q(\BW)}\left[\BW^\top \right](\phi_i\BPs)^{-1}  \Bv_i + \ln p(\Bh_i) + \text{const.}
    \end{align}
where we have absorbed the terms that do not depend on $\Bh_i$ into the constant term.
Using the expression of the second moment $\mathbb{E}_{Q(\BW)}[\Bw_j \Bw_j^\top] = \BSi_j^{(\Bw)} + \Bmu_j^{(\Bw)} \Bmu_j^{(\Bw)\top}$, 
the quadratic term reads
\begin{align}
    \mathbb{E}_{Q(\BW)}\left[\BW^\top (\phi_i\BPs)^{-1} \BW\right]
    &= \BM^{(\Bw)\top}(\phi_i\BPs)^{-1}\BM^{(\Bw)} + \frac{1}{\phi_i}\BGa^{(\Bw)}~,
    &\BGa^{(\Bw)} &\equiv \sum_{j=1}^F \frac{1}{\psi_j}\BSi_j^{(\Bw)}~.
\end{align}
Note that $\BGa^{(\Bw)}$ vanishes if we impose no variational structure on $\BW$, while everything else remains, at least formally, unchanged.
Collecting terms into the quantities
\begin{align}
    \BLa_i^{(\Bw)} &\equiv \BM^{(\Bw)\top}(\phi_i\BPs)^{-1}\BM^{(\Bw)} + \frac{1}{\phi_i}\BGa^{(\Bw)}~,
    &\Bbe_i^{(\Bw)} &\equiv \BM^{(\Bw)\top}(\phi_i\BPs)^{-1}\Bv_i~,
\end{align}
the update for $\Bh_i$ takes the form
\begin{align}
    \label{eq:lnQh}
    \ln Q^\star(\Bh_i) &= -\frac{1}{2}\Bh_i^\top\BLa_i^{(\Bw)}\Bh_i + \Bh_i^\top\Bbe_i^{(\Bw)} + \ln p(\Bh_i) + \text{const}(\Bh_i)~.
    \end{align}
To derive explicit formulas for $Q^\star(\Bh_i)$ updates, we need to specify the prior $p(\Bh_i)$. 
Next, we consider two relevant choices for the prior family, namely the Gaussian and the Laplace priors.

\paragraph{Gaussian prior.} For $p(\Bh_i)=\Ncal(\Bzero,\BI)$, \eqref{eq:lnQh} is quadratic, and
$Q^\star(\Bh_i)=\Ncal\bigl(\Bmu_i^{(\Bh)},\BSi_i^{(\Bh)}\bigr)$ with
\begin{align}
    \BSi_i^{(\Bh)} &= \bigl(\BI+\BLa_i^{(\Bw)}\bigr)^{-1}~, & \Bmu_i^{(\Bh)} &= \bigl(\BI+\BLa_i^{(\Bw)}\bigr)^{-1}\Bbe_i^{(\Bw)}~.
\end{align}
If $\BH$ has no variational structure and is treated as a point estimate, the only changes are that there is no
posterior covariance, $\BSi_i^{(\Bh)}=0$, and the updated parameters reduce to the mode of the posterior, i.e.,
$\Bh_i^\star = \Bmu_i^{(\Bh)}$ since for a Gaussian it coincides with its mean. 

\paragraph{Laplace prior.} 
For $p(\Bh_i)= \left(\frac{\lambda}{2}\right)^K\exp(-\lambda\|\Bh_i\|_1)$, \eqref{eq:lnQh} is no longer quadratic, 
and $Q^\star(\Bh_i)$ does not have a closed-form Gaussian expression. 
Following \cite{Hochreiter:10}, we use the inequality $|h|\leq \frac{h^2}{2\xi} + \frac{\xi}{2}$ for any $\xi>0$ to write
\begin{align}
       \ln p(\Bh_i)\geq K \ln \frac{\lambda}{2} - \frac{\lambda}{2} \left( \Bh_i^\top \BXi_i^{-1} \Bh_i + \tr\BXi_i \right)~, \label{eq:laplace_bound}
\end{align}
which allows us to approximate a Laplace distribution with a Gaussian with covariance $\BXi_i/\lambda$, where $\BXi_i=\diag(\xi_{i1},\dots,\xi_{iK})$. 
Plugging this back into \eqref{eq:lnQh}, we obtain now a Gaussian expression with 
\begin{align}
       \BSi_i^{(\Bh)} &= \bigl(\lambda\BXi_i^{-1} + \BLa_i^{(\Bw)}\bigr)^{-1}~, & \Bmu_i^{(\Bh)} &= \bigl(\lambda\BXi_i^{-1} + \BLa_i^{(\Bw)}\bigr)^{-1}\Bbe_i^{(\Bw)}~.
\end{align}
The price that we have to pay is that now the ELBO $\Fcal[Q,\BXi]$ depends on the auxiliary variables $\BXi_i$, which need to be optimized as well. 
This is however consistent with the overall optimization problem since 
\begin{align}
       \Fcal[Q]\geq \Fcal[Q,\BXi]=-\frac{\lambda}{2} \sum_{i=1}^N \tr\left( \BXi_i^{-1} \bbE_{Q(\Bh_i)}\left[\Bh_i \Bh_i^\top\right] + \BXi_i \right) + \text{const}(\BXi)~,
\end{align}
where we used the fact that $\BXi_i$ is diagonal, which then constitutes a further bound on the ELBO.
Setting to zero the derivative with respect to $\BXi_i$, we obtain
\begin{align}
\BXi_i^\star = \left[ \BI \ast \left( \Bmu_i^{(\Bh)}\Bmu_i^{(\Bh)\top} + \BSi_i^{(\Bh)} \right) \right]^{\frac{1}{2}}~, \label{eq:Xi_star}
\end{align}
where $\ast$ is the Hadamard (element-wise) product, that keeps the diagonal of $\bbE_{Q(\Bh_i)}[\Bh_i\Bh_i^\top]$, and the square root is taken elementwise.

If $\BH$ is treated as a point estimate, again we have $\BSi_i^{(\Bh)}=\Bzero$, and the optimal update reduces to
\begin{align}
\Bh_i^\star &= \bigl(\lambda\BXi_i^{-1} + \BLa_i^{(\Bw)}\bigr)^{-1}\Bbe_i^{(\Bw)}~,
&\BXi_i^\star &= \left[ \BI \ast \left( \Bh_i^\star \Bh_i^{\star\top} \right) \right]^{\frac{1}{2}} = \diag\left( |\Bh_i^\star| \right)~.
\end{align}

\subsubsection{M-step for the noise parameters}

The noise distributions $\BPs, \BPh$ are model parameters and are point-estimated by maximizing $\Fcal$, and since these
do not appear in the variational distribution, $\Fcal = \bbE_{Q}[\ln p(\BV \mid \BH, \BW)] + \text{const}(\BPs, \BPh)$, the problem reduces to standard MLE. 
Using the separable (rank-1) structure $\phi_i\psi_j$ of the noise variances in the likelihood \eqref{eq:likelihood}
\begin{align}
\mathbb{E}_Q[\ln p(\BV|\BH,\BW)] % &= \mathbb{E}_Q\left[-\frac{1}{2} \sum_{i,j} \left[ \ln(2\pi \phi_i\psi_j) + \frac{(v_{ij} - \Bh_i^\top \Bw_j)^2}{\phi_i\psi_j} \right]\right]\nonumber\\
&= -\frac{1}{2} \sum_{i,j} \left[ \ln(2\pi \phi_i\psi_j) + \frac{R_{ij}}{\phi_i\psi_j} \right]~,
\end{align}
where we defined the expectation term 
\begin{align}
       \label{eq:Rij}
R_{ij} &\equiv \mathbb{E}_Q\big[(v_{ij} - \Bh_i^\top \Bw_j)^2\big] \nonumber\\
&= v_{ij}^2 - 2 v_{ij} \Bmu_i^{(\Bh)\top} \Bmu_j^{(\Bw)} + \tr\left(\mathbb{E}_{Q(\BH)}[\Bh_i\Bh_i^\top] \mathbb{E}_{Q(\BW)}[\Bw_j\Bw_j^\top]\right) \nonumber\\
&= v_{ij}^2 - 2 v_{ij} \Bmu_i^{(\Bh)\top} \Bmu_j^{(\Bw)} + \tr\left((\BSi_i^{(\Bh)} + \Bmu_i^{(\Bh)}\Bmu_i^{(\Bh)\top})(\BSi_j^{(\Bw)} + \Bmu_j^{(\Bw)}\Bmu_j^{(\Bw)\top})\right)~,
\end{align}
where we leveraged the linearity of the trace and the factorization of the variational distribution. 
Now, optimizing with respect to the noise parameters $\phi_i$ and $\psi_j$ leads to the updates
\begin{align}
\phi_i^\star &= \frac{1}{F} \sum_{j} \frac{R_{ij}}{\psi_j}~, &\psi_j^\star &= \frac{1}{N} \sum_{i} \frac{R_{ij}}{\phi_i}~.
\end{align}

\subsubsection{Symmetry transformation}
\label{sec:symmetry_2d}

\begin{wrapfigure}{r}{0.31\textwidth}
\vspace{-10pt}
\centering
\includegraphics[width=0.30\textwidth]{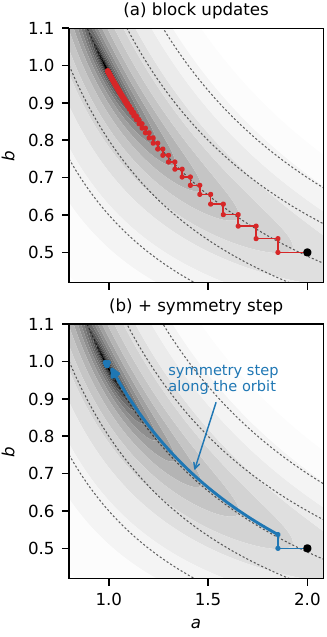}
\vspace{-4pt}
\caption{{\small (a) Block updates zig-zag along $ab \approx x$; (b) the symmetry step moves along the orbit $ab = \text{const}$ (dotted) to its maximum. Shading: distance to the optimal ELBO.}}
\label{fig:symmetry_toy}
\vspace{-14pt}
\end{wrapfigure}

Next we analyze the symmetries of the likelihood and the ELBO, and show how we can exploit them to 
speed up the optimization process \citep{Liu:98,Luttinen:10,Qi:07}. 
The model \eqref{eq:2dmodel} is invariant under a $G=GL(K)$ transformation, acting on the latent factors as
\begin{align}
       \label{eq:Caction}
  (\BH,\BW) \mapsto (\BH \BC, \BW (\BC^{-1})^\top) \qquad \text{for } \BC \in GL(K)~.
\end{align}
The ELBO, instead, is only invariant under a subgroup $G_0 \subseteq G$, which depends on the choice of the variational families and the priors.
Thus, the idea is to perform an ELBO-maximizing step along the orbit of $G$. Otherwise, the maximum needs to be reached only through the combination 
of E- and M-steps alone, which is then inherently inefficient since they cannot directly optimize along the symmetry orbit.
Figure~\ref{fig:symmetry_toy} illustrates this on the rank-one toy model $x = ab + \epsilon$ with scalar factors ($x = 1$, $\sigma^2 = 0.02$, standard Gaussian priors, point estimates): block updates zig-zag slowly along the orbits, whereas adding a step along the orbit reaches the optimum within a few steps.

The action \eqref{eq:Caction} induces an action on the variational distribution of the latent factors: for $\BC\in GL(K)$ we denote by $Q_{\BC}$ the distribution of 
$(\BH\BC,\BW(\BC^{-1})^\top)$ when $(\BH,\BW)\sim Q$, so that $\bbE_{Q_{\BC}}[f(\BH,\BW)]=\bbE_Q\bigl[f(\BH\BC,\BW(\BC^{-1})^\top)\bigr]$ for any function $f$.
For the ELBO to be comparable along this action, $Q_{\BC}$ must remain in the variational family $\Qcal$. We therefore restrict to the subgroup of admissible transformations
\begin{align}
  G_{\Qcal} = \bigl\{\BC\in GL(K) \;\big|\; Q_{\BC}\in\Qcal \text{ for all } Q\in\Qcal\bigr\}~.
\end{align}
The orbit of $Q$ under $G_{\Qcal}$ is the set of all variational distributions obtained from $Q$ by an admissible transformation,
\begin{align}
  \mathcal{O}(Q) \equiv G_{\Qcal}\cdot Q = \bigl\{\, Q_{\BC} \;\big|\; \BC\in G_{\Qcal} \,\bigr\}~.
\end{align}
Now we can compute the difference in the ELBO along an orbit. Since the likelihood term is invariant under the action, it cancels and
\begin{align}
  \phi_Q(\BC) \equiv \Fcal[Q_{\BC}] - \Fcal[Q]
  &= \KL\left(Q \,\|\, p(\BH)p(\BW)\right) - \KL\left(Q_{\BC} \,\|\, p(\BH)p(\BW)\right) \nonumber\\
  &= (N-F)\ln|\det\BC| + \bbE_{Q}\left[\ln\frac{p(\BH\BC)}{p(\BH)}\right] + \bbE_{Q}\left[\ln\frac{p\bigl(\BW(\BC^{-1})^\top\bigr)}{p(\BW)}\right]~,
\end{align}
where in the second line we used $\bbE_{Q_{\BC}}[f(\BH,\BW)]=\bbE_Q\bigl[f(\BH\BC,\BW(\BC^{-1})^\top)\bigr]$ for the prior terms. %, and the fact that the entropy changes as $\mathcal{H}[Q_{\BC}]=\mathcal{H}[Q]+(N-F)\ln|\det\BC|$.
More generally, let $n_{\Bh}=N$ if $\BH$ is treated variationally and $n_{\Bh}=0$ if it is a point estimate, and $\pi_{\Bh}=1$ if $\BH$ has a prior and $\pi_{\Bh}=0$ otherwise (ML), and analogously $n_{\Bw}\in\{F,0\}$ and $\pi_{\Bw}\in\{0,1\}$. Since the entropy is present only for variational blocks and the prior term only for blocks with a prior,
\begin{align}
  \phi_Q(\BC) = (n_{\Bh}-n_{\Bw})\ln|\det\BC|
  + \pi_{\Bh}\,\bbE_{Q}\left[\ln\frac{p(\BH\BC)}{p(\BH)}\right]
  + \pi_{\Bw}\,\bbE_{Q}\left[\ln\frac{p\bigl(\BW(\BC^{-1})^\top\bigr)}{p(\BW)}\right]~,
\end{align}
where for a point-estimated block the expectation reduces to the evaluation at the point estimate.

Now, since $G$ is a Lie group with Lie algebra $\mathfrak{g}$, we assume that
$G_{\Qcal}$ is also a Lie group with Lie algebra $\mathfrak{g}_{\Qcal}$. 
The derivative of $\phi_Q$ at the identity along a direction $\BX$ reads
\begin{align}
  \frac{d}{d\epsilon}\phi_Q\left(e^{\epsilon\BX}\right)\Big|_{\epsilon=0} &= \tr\left(\BG[Q]\,\BX\right)~, &\BX&\in\mathfrak{g}_{\Qcal}~, \label{eq:gg_G}
\end{align}
where we defined the gradient $\BG[Q] \equiv \nabla_{\BC}\phi_Q(\BI)^\top$ 
\begin{align}
  \BG[Q] = (n_{\Bh}-n_{\Bw})\BI + \pi_{\Bh}\sum_i\bbE_Q\left[\nabla\ln p(\Bh_i)\,\Bh_i^\top\right] - \pi_{\Bw}\sum_j\bbE_Q\left[\Bw_j\,\nabla\ln p(\Bw_j)^\top\right]~. \label{eq:gg_G_linear}
\end{align}
The symmetry step replaces $Q$ by the distribution on its orbit with the largest ELBO,
\begin{align}
  Q \leftarrow Q_{\BC^\star}~, \qquad \BC^\star = \arg\max_{\BC\in G_{\Qcal}}\phi_Q(\BC)~.
\end{align}
Since $\phi_Q(\BC e^{\epsilon\BX}) = \phi_Q(\BC) + \phi_{Q_{\BC}}(e^{\epsilon\BX})$, the derivative of $\phi_Q$ at $\BC$ is given by the symmetry gradient of the transformed distribution, and $\BC^\star$ is characterized by
\begin{align}
  \BG\left[Q_{\BC^\star}\right] = \Bzero \qquad \text{(projected onto } \mathfrak{g}_{\Qcal})~.
\end{align}
In particular, after the step $\BG[Q]=\Bzero$, which is the condition satisfied by every stationary point of the ELBO, since a stationary point is in particular stationary along its orbit. 

The specific form of the symmetry step depends on the form of the prior distributions. 
We discuss here some illustrative cases.
We denote $n\equiv n_{\Bh}-n_{\Bw}$, and
\begin{align}
  \BA \equiv &\bbE_Q[\BH^\top\BH] = \BM^{(\Bh)\top}\BM^{(\Bh)}+\sum_i\BSi_i^{(\Bh)}~,\nonumber\\
  \BB \equiv &\bbE_Q[\BW^\top\BW] = \BM^{(\Bw)\top}\BM^{(\Bw)}+\sum_j\BSi_j^{(\Bw)}~.
\end{align}

\paragraph{Gaussian priors.} Here $n=N-F$, and $G_{\Qcal}=GL(K)$.
With $\nabla\ln p(\Bh_i)=-\Bh_i$ and $\nabla\ln p(\Bw_j)=-\Bw_j$, 
the stationarity condition $\BG[Q_{\BC}]=\Bzero$ becomes
\begin{align}
  \label{eq:stat_symm_gauss_var}
  n\BI - \BC^\top\BA\BC + \BC^{-1}\BB\BC^{-\top} = \Bzero~,
\end{align}
since $\BA$ and $\BB$ transform under the action as
\begin{align}
  \BA_{\BC} &\equiv \bbE_{Q_{\BC}}[\BH^\top\BH] = \bbE_Q[\BC^\top\BH^\top\BH\BC] = \BC^\top\BA\BC~, \nonumber\\
  \BB_{\BC} &\equiv \bbE_{Q_{\BC}}[\BW^\top\BW] = \BC^{-1}\BB\BC^{-\top}~.
\end{align}
Defining $\BP\equiv\BC\BC^\top$, \eqref{eq:stat_symm_gauss_var} becomes the algebraic Riccati equation \citep{bordyuh2025exact}
\begin{align}
  \BP\BA\BP - n\BP - \BB = \Bzero~. \label{eq:riccati}
\end{align}
To solve it, we set $\BP=\BA^{-1/2}\BY\BA^{-1/2}$ with $\BY$ symmetric positive definite, so that \eqref{eq:riccati} becomes
\begin{align}
  \BY^2 - n\BY = \BA^{1/2}\BB\BA^{1/2}~.
\end{align}
Since $\BA^{1/2}\BB\BA^{1/2}$ is symmetric it can be diagonalized, $\BA^{1/2}\BB\BA^{1/2}= \BO\BGa\BO^\top , \BGa=\diag(\gamma_1,\dots,\gamma_K)$, with $\BO\in O(K)$ an orthogonal matrix,
and $\gamma_k>0$ since $\BA$ and $\BB$ are positive definite. 
Now we look for solutions of the form $\BY = \BO\BD\BO^\top$ with $\BD$ diagonal, so that \eqref{eq:riccati} becomes
\begin{align}
  \BD^2 - n\BD &= \BGa~,  &d_k^2 - n d_k &= \gamma_k~.
\end{align}
Putting all together, the positive definite solution of \eqref{eq:riccati} is 
\begin{align}
  \BC^\star &= \BA^{-1/2}\BO\BD^{1/2}~, & d_k &= \frac{n+\sqrt{n^2+4\gamma_k}}{2}~.
\end{align}
The solution is unique up to $\BC^\star\BR$ with $\BR\in O(K)$, which leaves $\BP$ invariant and is an exact symmetry of the ELBO.
After the step, using $\gamma_k/d_k=d_k-n$, the second moments are diagonal,
\begin{align}
  \BA_{\BC^\star} &= \BD~, & \BB_{\BC^\star} &= \BD^{-1/2}\BGa\BD^{-1/2} = \BD-n\BI~,
\end{align}
so that $\BG[Q_{\BC^\star}]=\Bzero$. %: the step decorrelates the components in both $\BH$ and $\BW$ and balances their scales.

\paragraph{Gaussian prior on $\BH$, point estimate for $\BW$ without prior.} Here $n_{\Bh}=N$, $n_{\Bw}=0$ and $\pi_{\Bw}=0$, so that $n=N$, and $G_{\Qcal}=GL(K)$ for full covariances $\BSi_i^{(\Bh)}$.
The stationarity condition $\BG[Q_{\BC}]=\Bzero$ becomes
\begin{align}
  N\BI - \BC^\top\BA\BC = \Bzero~, \label{eq:stat_whiten}
\end{align}
i.e., the Riccati equation \eqref{eq:riccati} with $\BB=\Bzero$, whose positive definite solution is $\BP^\star=N\BA^{-1}$. Hence
\begin{align}
  \BC^\star &= \sqrt{N}\,\BA^{-1/2}\BR~, &\BR&\in O(K)~.
\end{align}
The step whitens the codes, $\BA_{\BC^\star}=N\BI$, matching the second moment of the prior, while the loadings absorb the inverse transformation, $\BW\leftarrow\tfrac{1}{\sqrt N}\BW\BA^{1/2}\BR$, leaving the fit unchanged. This is the variational counterpart of the PX-EM step for factor analysis \citep{Liu:98}.

\paragraph{RFN.} This is the previous case with the rectified means $\Bm_i^{(\Bh)}\geq\Bzero$ of Section~\ref{sec:constrained_2d} in place of $\Bmu_i^{(\Bh)}$. 
Since only transformations that preserve the sign of the codes are admissible, and we require $G_{\Qcal}$ to be a group, $G_{\Qcal}$ reduces to $\BC=\diag(c_1,\dots,c_K)$ with $c_k>0$, and only the diagonal of \eqref{eq:stat_whiten} is relevant,
\begin{align}
  N - c_k^2A_{kk} &= 0~, & A_{kk} &= \sum_i\bbE_Q[h_{ik}^2]=\sum_i\Bigl[\bigl(m_{ik}^{(\Bh)}\bigr)^2+\bigl(\BSi_i^{(\Bh)}\bigr)_{kk}\Bigr]~,
\end{align}
with solution $c_k^\star=(N/A_{kk})^{1/2}$, which is the global maximum since $\phi_Q(\BC)=\sum_k\bigl[N\ln c_k-\tfrac12(c_k^2-1)A_{kk}\bigr]$ is concave in $\ln c_k$.
Instead of whitening the codes, the step now only normalizes each component, $\frac1N\sum_i\bbE_Q[h_{ik}^2]=1$, while the $k$-th column of $\BW$ is rescaled by $1/c_k^\star$, leaving the fit unchanged.
This is the counterpart, consistent with the ELBO, of the normalization step of RFN, which rescales the codes using only the posterior means.

\subsubsection{Constrained Optimization}
\label{sec:constrained_2d}

We now want to include constraints on the posterior distributions of $\BH$ and $\BW$.
Let $\Qcal_c$ denote the family of posterior distributions satisfying the desired constraints.
For definiteness, we focus on the posterior of $\BH$. With $Q(\BW)$ fixed, the ELBO \eqref{eq:elbo_factorized}, written in terms of
the optimal unconstrained posterior $Q^\star(\BH)$ \eqref{eq:variational_updatesH}, reads
\begin{align}
  \Fcal[Q(\BH)] = -\KL\left[Q(\BH)\,\|\,Q^\star(\BH)\right] + \text{const}~,
\end{align}
so our goal is to maximize the above over the space of constrained posteriors,
\begin{align}
    Q^\star_c(\BH) &= \arg\min_{Q(\BH) \in \Qcal_c} \KL\left[Q(\BH)\,\|\,Q^\star(\BH)\right]~.
\end{align}
A common choice, introduced in the original RFN \citep{Clevert:15nips}, is to require the posterior to be rectified, that is, its mean to be
non-negative, $\mathbb{E}_Q[\Bh_i] \geq \mathbf{0}$.
To enforce the constraint, we introduce Lagrange multipliers $\Bnu_i \geq \mathbf{0}$, and the modified ELBO becomes
\begin{align}
\Fcal_c[Q, \Bnu] &= -\KL\left[Q(\BH)\,\|\,Q^\star(\BH)\right] + \sum_i \Bnu_i^\top \mathbb{E}_Q[\Bh_i]~.
\end{align}
Differentiating with respect to $Q(\BH)$, we find the optimal constrained posterior distribution
\begin{align}
    Q^\star_c(\BH) = Q^\star(\BH) \frac{e^{\sum_i \Bnu_i^\top \Bh_i}}{\bbE_{Q^\star}\left[e^{\sum_i \Bnu_i^\top \Bh_i}\right]}
    = \prod_i Q^\star(\Bh_i) \frac{e^{\Bnu_i^\top \Bh_i}}{e^{ \Bnu_i^\top \Bmu_i^{(\Bh)} + \frac12 \Bnu_i^\top \BSi_i^{(\Bh)}\Bnu_i }} ~.
\end{align}
In particular, for each individual factor $\Bh_i$ the distribution is still Gaussian, with the same covariance and a shifted mean,
\begin{align}
    Q^\star_c(\Bh_i) &= \mathcal{N}(\Bh_i ; \Bm_i^{(\Bh)}, \BSi_i^{(\Bh)})~, & \Bm_i^{(\Bh)} &\equiv \Bmu_i^{(\Bh)} + \BSi_i^{(\Bh)}\Bnu_i~.
\end{align}
The Lagrange multipliers are determined by substituting back the solution into the ELBO $\Fcal_c[Q^\star_c, \Bnu]$ and minimizing for each $i$,
\begin{align}
   \Bnu_i^\star &= \arg\min_{\Bnu \geq \mathbf{0}} g_i(\Bnu)~, & g_i(\Bnu) &= \Bnu^\top \Bmu_i^{(\Bh)} + \frac{1}{2} \Bnu^\top \BSi_i^{(\Bh)} \Bnu~.
\end{align}
Since $g_i$ is strictly convex with gradient $\nabla g_i(\Bnu)=\Bmu_i^{(\Bh)}+\BSi_i^{(\Bh)}\Bnu=\Bm_i^{(\Bh)}$, at the minimum each component must satisfy: if $\nu_{ik}>0$ the derivative must vanish, $m_{ik}^{(\Bh)}=0$, while if $\nu_{ik}=0$, $\nu_{ik}$ can only increase, so $m_{ik}^{(\Bh)}\geq 0$.
Note however that $m_{ik}^{(\Bh)}=\mu_{ik}^{(\Bh)}+\sum_j\big(\BSi_i^{(\Bh)}\big)_{kj}\nu_{ij}$ also depends on the other multipliers, so in general $m_{ik}^{(\Bh)}\neq\mu_{ik}^{(\Bh)}$ even for $\nu_{ik}=0$, and the conditions do not decouple.
Thus we can write the resulting conditions as
\begin{align}
  \Bnu_i &\geq \mathbf{0}~, & \Bm_i^{(\Bh)} &\geq \mathbf{0}~, & \nu_{ik}\, m_{ik}^{(\Bh)} &= 0~,
\label{eq:KKT_conditions}
\end{align}
which, by convexity of $g_i$, are also sufficient.
Denoting by $S_i=\{k:\nu_{ik}>0\}$ the set of ``on'' constraints and by $\bar S_i$ its complement, the conditions $\Bm^{(\Bh)}_{i,S_i}=\mathbf{0}$ and $\Bnu_{i,\bar S_i}=\mathbf{0}$ give
\begin{align}
  \Bnu_{i,S_i} &= -\big(\BSi^{(\Bh)}_{i,S_iS_i}\big)^{-1}\Bmu^{(\Bh)}_{i,S_i}~, & \Bm^{(\Bh)}_{i,\bar S_i} &= \Bmu^{(\Bh)}_{i,\bar S_i} - \BSi^{(\Bh)}_{i,\bar S_i S_i}\big(\BSi^{(\Bh)}_{i,S_iS_i}\big)^{-1}\Bmu^{(\Bh)}_{i,S_i}~.
\label{eq:KKT_active_set}
\end{align}
The only remaining question is how to find the set $S_i$.
This can be achieved by cycling over $k$ and updating
\begin{align}
  \nu_{ik}&\leftarrow\max\Big(0,\,\nu_{ik}-m^{(\Bh)}_{ik}\big/\big(\BSi_i^{(\Bh)}\big)_{kk}\Big)~, & \Bm^{(\Bh)}_i&\leftarrow\Bmu^{(\Bh)}_i+\BSi^{(\Bh)}_i\Bnu_i~,
\end{align}
until the conditions \eqref{eq:KKT_conditions} are satisfied. Each update minimizes $g_i$ exactly in $\nu_{ik}$, so the iteration converges to the unique minimum.

Equivalently, the constrained mean is the projection of $\Bmu_i^{(\Bh)}$ onto the non-negative orthant in the metric $\big(\BSi_i^{(\Bh)}\big)^{-1}$,
\begin{align}
    \Bm_i^{(\Bh)} = \arg\min_{\Bm \geq \mathbf{0}} \big(\Bm - \Bmu_i^{(\Bh)}\big)^\top \big(\BSi_i^{(\Bh)}\big)^{-1} \big(\Bm - \Bmu_i^{(\Bh)}\big)~,
\label{eq:KKT_projection}
\end{align}
whose conditions coincide with the ones above. For diagonal $\BSi_i^{(\Bh)}$ the components decouple, $S_i=\{k:\mu_{ik}^{(\Bh)}<0\}$, and we recover the rectification $\Bm_i^{(\Bh)} = \max\big(\mathbf{0}, \Bmu_i^{(\Bh)}\big)$ used in RFN \citep{Clevert:15nips}.
In all subsequent updates, the rectified mean $\Bm_i^{(\Bh)}$ replaces $\Bmu_i^{(\Bh)}$, i.e.\ in $\BM$, in the second moments $\bbE_Q[\Bh_i\Bh_i^\top]=\Bm_i^{(\Bh)}\Bm_i^{(\Bh)\top}+\BSi_i^{(\Bh)}$ entering the updates of $\BW$, of the noise variances and of $\BXi_i^\star$, and in the symmetry transformation. Since $Q^\star_c$ is the exact maximizer of the ELBO within $\Qcal_c$, the updates still increase the ELBO monotonically.

\section{Generalized Tensor Factor Networks}
\label{sec:gtfn_tensor}

Now we turn to the order-$D$ generalization of the above construction. As before, 
we will derive a fully variational model, in which each mode has its own 
variational and prior structure. The point estimated case is obtained by simply taking
the posterior for the mode to be a delta function, with vanishing variance. 

We take over the notation from the matrix case for all quantities up to order 2, and we
denote order-$D$ tensors with $D\geq3$ with bold calligraphic letters, e.g., $\VCal$
with entries $v_{\Bi}$, indexed by the multi-index $\Bi=(i_1,\dots,i_D)$, with $i_d \in \{1,\dots,N_d\}$ for each mode $d=1,\dots,D$.
We refer to appendix \ref{app:tensor_products} for a review of common tensor products used throughout this work \citep{Kolda:09}.

\subsection{The Generative Model}

Let $\VCal \in \bbR^{N_1 \times N_2 \times \cdots \times N_D}$ be the observation tensor. 
For each mode $d$ we introduce a factor matrix
 $\BA^{(d)} \in \bbR^{N_d \times K}$ with row $i_d$ equal to $\Ba_{i_d}^{(d)}\in \bbR^{K}$, and column $k$ equal to $\Bfraka^{(d)}_k\in \bbR^{N_d}$,
 so $\BA^{(d)} = [\Bfraka^{(d)}_1,\dots,\Bfraka^{(d)}_K] = [\Ba^{(d)}_1,\dots,\Ba^{(d)}_{N_d}]^\top$.
Our model choice is a noisy multilinear factorization
\begin{align}
\label{eq:model_tensor}
\VCal &= \sum_{k=1}^K \Bfraka^{(1)}_k\circ\dots\circ\Bfraka^{(D)}_k + \ECal~,
\end{align}
where $\ECal$ is a noise tensor, for which we assume a separable structure
\begin{align}
\ECal &= \ZCal\times_1\big(\BPs^{(1)}\big)^{1/2}\times_2\cdots\times_D\big(\BPs^{(D)}\big)^{1/2}~, & z_{\Bi}&\sim\Ncal(0,1)~,
\end{align}
with $\BPs^{(d)}=\diag\big(\psi^{(d)}_1,\dots,\psi^{(d)}_{N_d}\big)$ and $\times_d$ the mode-$d$ product (see appendix \ref{app:tensor_products}), or elementwise $e_{\Bi}\sim\Ncal\big(0,\prod_{d=1}^D\psi^{(d)}_{i_d}\big)$. 
This construction defines the likelihood of the generative model as
\begin{align}
p(\VCal \mid \{\BA^{(d)}\}, \{\BPs^{(d)}\}) = \prod_{\Bi} \Ncal\Big(v_{\Bi} \;\Big|\; \sum_{k=1}^K \prod_{d=1}^D a^{(d)}_{i_d k}, \prod_{d=1}^D \psi^{(d)}_{i_d}\Big)~,
\end{align}
and, as before, the full generative model is obtained by specifying priors $p(\BA^{(d)})$ over the factor matrices, 
$p(\VCal, \{\BA^{(d)}\}, \{\BPs^{(d)}\}) = p(\VCal \mid \{\BA^{(d)}\}, \{\BPs^{(d)}\}) \prod_{d=1}^D p(\BA^{(d)})$.

\subsubsection{The mode-\texorpdfstring{$d$}{d} view}

Here we show how the likelihood can be expressed for the mode-$d$ view of the tensor, analogous to the decomposition
into rows and columns in the matrix case. 
Using the associativity of the Hadamard product we can rewrite
\begin{align}
  \label{eq:mode_d_view}
v_{\Bi} % &=  \Ba^{(d)\top}_{i_d} \left(\mathop{\ast}_{d'\neq d} \Ba^{(d')}_{i_{d'}}\right) + e_{\Bi}\nonumber\\
&= \Ba^{(d)\top}_{i_d} \Bb_{\Bi}^{(-d)} + e_{\Bi}~,
&\Bb_{\Bi}^{(-d)} \equiv& \mathop{\ast}_{d'\neq d} \Ba^{(d')}_{i_{d'}} \in \bbR^K~.
\end{align}
Stacking up all the $\Bb_{\Bi}^{(-d)}$ vectors as rows gives the matrix
\begin{align}
  \label{eq:BB_minus_d_view}
\BB^{(-d)} &=  \bigodot_{d'\neq d}\BA^{(d')}\in \bbR^{F_d\times K}~.
\end{align}
For the noise, each row of the mode-$d$ view has covariance $\psi^{(d)}_{i_d} \BPs^{(-d)}$, where
\begin{align}
\BPs^{(-d)} &= \bigotimes_{d'\neq d}\BPs^{(d')} \in\bbR^{F_d\times F_d}~, & F_d&\equiv\prod_{d'\neq d}N_{d'}~,
\end{align}
is diagonal with entries $\prod_{d'\neq d}\psi^{(d')}_{i_{d'}}$, ordered as the rows of $\BB^{(-d)}$ since the Kronecker and Khatri--Rao products are taken in the same order.
Denoting by $\Bv^{(d)}_{i_d}\in\bbR^{F_d}$ the vector of entries $v_{\Bi}$ at fixed $i_d$, ordered in the same way, the likelihood factorizes over the slices of mode $d$,
\begin{align}
\label{eq:likelihood_mode_fact}
p(\VCal \mid \{\BA^{(d)}\}, \{\BPs^{(d)}\}) = \prod_{i_d=1}^{N_d} \Ncal\Big(\Bv^{(d)}_{i_d} \;\Big|\; \BB^{(-d)}\Ba^{(d)}_{i_d}, \psi^{(d)}_{i_d}\BPs^{(-d)}\Big)~.
\end{align}

The advantage of these $D$ mode views is that it allows us to reduce the tensor problem, at least formally,
to a collection of matrix ones. Thus, the majority of results we derive in the previous section
will apply directly here upon identifying the correct quantity correspondence.

\subsection{Variational Inference}

We again introduce a variational distribution $Q(\{\BA\})$ to approximate the true posterior $p(\{\BA\}\mid\VCal)$ by maximizing the ELBO
\begin{align}
\Fcal[Q] &= \bbE_Q\left[\ln p(\VCal\mid\{\BA\})\right] - \KL\left(Q(\{\BA\})\,\|\,\textstyle\prod_d p(\BA^{(d)})\right) \nonumber\\
&= \ln p(\VCal) - \KL\left(Q(\{\BA\})\,\|\,p(\{\BA\}\mid\VCal)\right)~. \label{eq:elbo_tensor}
\end{align}

\subsubsection{E-Step for the Latent Factors}

As in the 2d case, let us assume the mean-field factorization over modes $Q(\{\BA\})=\prod_{d=1}^D Q(\BA^{(d)})$. Block coordinate ascent on $\Fcal$ gives, for each mode,
\begin{align}
\label{eq:Q_star}
\ln Q^\star(\BA^{(d)}) &= \bbE_{Q_{-d}}\left[\ln p(\VCal,\{\BA\})\right] + \mathrm{const}~, & Q_{-d}&\equiv\prod_{d'\neq d}Q(\BA^{(d')})~.
\end{align}

Since, given the other modes, the likelihood factorizes over the slices of mode $d$, eq.~\eqref{eq:likelihood_mode_fact}, and the prior factorizes over rows, the optimum factorizes further, $Q^\star(\BA^{(d)})=\prod_{i_d} Q(\Ba^{(d)}_{i_d})$, with
\begin{align}
\ln Q^\star(\Ba^{(d)}_{i_d}) &= -\frac12\Ba_{i_d}^{(d)\top}\bbE_{Q_{-d}}\left[\BB^{(-d)\top}\left(\psi^{(d)}_{i_d}\BPs^{(-d)}\right)^{-1}\BB^{(-d)}\right]\Ba^{(d)}_{i_d} \nonumber\\
&\quad +\Ba_{i_d}^{(d)\top}\bbE_{Q_{-d}}\left[\BB^{(-d)\top}\right]\left(\psi^{(d)}_{i_d}\BPs^{(-d)}\right)^{-1}\Bv^{(d)}_{i_d} + \ln p(\Ba^{(d)}_{i_d}) + \mathrm{const}~.
\end{align}
This is the expression of the matrix case with $\BW\to\BB^{(-d)}$. 
The novelty is that $\BB^{(-d)}$ is now the Khatri--Rao product of $D-1$ independent random matrices, so that its moments 
have to be computed from those of the single modes. As before, we denote for each mode
\begin{align}
\Bmu^{(d)}_{i_d} &\equiv \bbE_{Q}[\Ba^{(d)}_{i_d}]~, &\BM^{(d)} &\equiv \bbE_{Q}[\BA^{(d)}]~, &\BSi^{(d)}_{i_d} &\equiv \Cov_{Q}(\Ba^{(d)}_{i_d})~,
\end{align}
as well as
\begin{align}
\BG^{(d)} &\equiv \bbE_{Q}\left[\BA^{(d)\top}\big(\BPs^{(d)}\big)^{-1}\BA^{(d)}\right] = \BM^{(d)\top}\big(\BPs^{(d)}\big)^{-1}\BM^{(d)} + \BGa^{(d)}~,
&\BGa^{(d)} &\equiv \sum_{i_d=1}^{N_d}\frac{1}{\psi^{(d)}_{i_d}}\BSi^{(d)}_{i_d}~.
\end{align}
However, in \eqref{eq:likelihood_mode_fact} the expectation is over the distribution $Q_{-d}$, which we derive next.
\begin{lemma}
\label{lem:KR_moments}
Under the mean-field factorization $Q_{-d}=\prod_{d'\neq d}Q(\BA^{(d')})$,
\begin{align}
\bbE_{Q_{-d}}\left[\BB^{(-d)}\right] &= \bigodot_{d'\neq d}\BM^{(d')} \equiv \BM^{(-d)}~, 
&\bbE_{Q_{-d}}\left[\BB^{(-d)\top}\big(\BPs^{(-d)}\big)^{-1}\BB^{(-d)}\right] &= \mathop{\ast}_{d'\neq d}\BG^{(d')}~.
\end{align}
\end{lemma}
\begin{proof}
  From \eqref{eq:BB_minus_d_view} we have that
  \begin{align}
    \bbE_{Q_{-d}}\left[\BB^{(-d)}\right] &=  \bbE_{Q_{-d}}\left[\bigodot_{d'\neq d}\BA^{(d')}\right] 
    = \bigodot_{d'\neq d}\bbE_{Q}\left[\BA^{(d')} \right] ~,
  \end{align}
  where we used the independence of the factors under $Q_{-d}$, proving the first part of the lemma.

For the second moment, applying repeatedly the Khatri--Rao identity \eqref{eq:khatri_rao_identity}, since $\BB^{(-d)}$ is a Khatri--Rao product of the $\BA^{(d')}$ for $d'\neq d$ and $\BPs^{(-d)}$ is the Kronecker product of the corresponding $\BPs^{(d')}$, we have
\begin{align}
\BB^{(-d)\top}\big(\BPs^{(-d)}\big)^{-1}\BB^{(-d)} = \mathop{\ast}_{d'\neq d}\left(\BA^{(d')\top}\big(\BPs^{(d')}\big)^{-1}\BA^{(d')}\right)~.
\end{align}
Now, each of the factors on the right-hand side depends only on the mode $d'$, so that, under the mean-field factorization, they are all independent, and we can take the expectation of each factor separately,
\begin{align}
\bbE_{Q_{-d}}\left[\BB^{(-d)\top}\big(\BPs^{(-d)}\big)^{-1}\BB^{(-d)}\right] = \mathop{\ast}_{d'\neq d}\bbE_{Q}\left[\BA^{(d')\top}\big(\BPs^{(d')}\big)^{-1}\BA^{(d')}\right] = \mathop{\ast}_{d'\neq d}\BG^{(d')}~.
\end{align}
\end{proof}
\noindent
Collecting terms into
\begin{align}
\BLa^{(-d)}_{i_d} &\equiv \frac{1}{\psi^{(d)}_{i_d}}\mathop{\ast}_{d'\neq d}\BG^{(d')}~,
&\Bbe^{(-d)}_{i_d} &\equiv \BM^{(-d)\top}\big(\psi^{(d)}_{i_d}\BPs^{(-d)}\big)^{-1}\Bv^{(d)}_{i_d}~,
\end{align}
the update for $\Ba^{(d)}_{i_d}$ takes, formally, the same form as in \eqref{eq:lnQh},
\begin{align}
\ln Q^\star(\Ba^{(d)}_{i_d}) &= -\frac{1}{2}\Ba^{(d)\top}_{i_d}\BLa^{(-d)}_{i_d}\Ba^{(d)}_{i_d} + \Ba^{(d)\top}_{i_d}\Bbe^{(-d)}_{i_d} + \ln p(\Ba^{(d)}_{i_d}) + \text{const}(\Ba^{(d)}_{i_d})~.
\end{align}
As in the matrix case, to derive explicit formulas for the mode-$d$ updates, we need to specify the prior $p(\BA^{(d)})$ distribution.
Again, we analyze explicitly the Gaussian and Laplace families.

\paragraph{Gaussian prior.} For $p(\Ba^{(d)}_{i_d})=\Ncal(\Bzero,\BI)$, the update is quadratic, and
$Q^\star(\Ba^{(d)}_{i_d})=\Ncal\bigl(\Bmu^{(d)}_{i_d},\BSi^{(d)}_{i_d}\bigr)$ with
\begin{align}
\label{eq:gauss_update_tensor}
\BSi^{(d)}_{i_d} &= \bigl(\BI+\BLa^{(-d)}_{i_d}\bigr)^{-1}~, & \Bmu^{(d)}_{i_d} &= \bigl(\BI+\BLa^{(-d)}_{i_d}\bigr)^{-1}\Bbe^{(-d)}_{i_d}~.
\end{align}
As in the matrix case, if mode $d$ is treated as a point estimate, $\BSi^{(d)}_{i_d}=\Bzero$ and $\Ba^{(d)\star}_{i_d}=\Bmu^{(d)}_{i_d}$.

\paragraph{Laplace prior.} For $p(\Ba^{(d)}_{i_d})\propto\exp(-\lambda_d\|\Ba^{(d)}_{i_d}\|_1)$, the bound \eqref{eq:laplace_bound} acts on the prior only, 
and the updates of the matrix case carry over with $\BLa^{(\Bw)}_i\to\BLa^{(-d)}_{i_d}$, $\Bbe^{(\Bw)}_i\to\Bbe^{(-d)}_{i_d}$ and, possibly, a different rate $\lambda_d$ for each mode, 
while $\BXi^{(d)}_{i_d}$ is updated as in \eqref{eq:Xi_star} with the moments of mode $d$, namely
\begin{align}
\BSi^{(d)}_{i_d} &= \bigl(\lambda_d\BXi^{(d)-1}_{i_d} + \BLa^{(-d)}_{i_d}\bigr)^{-1}~, & \Bmu^{(d)}_{i_d} &= \bigl(\lambda_d\BXi^{(d)-1}_{i_d} + \BLa^{(-d)}_{i_d}\bigr)^{-1}\Bbe^{(-d)}_{i_d}~, \nonumber\\
\BXi^{(d)\star}_{i_d} &= \left[ \BI \ast \left( \Bmu^{(d)}_{i_d}\Bmu^{(d)\top}_{i_d} + \BSi^{(d)}_{i_d} \right) \right]^{\frac{1}{2}}~.
\end{align}
If mode $d$ is treated as a point estimate, $\BSi^{(d)}_{i_d}=\Bzero$, and
\begin{align}
\Ba^{(d)\star}_{i_d} &= \bigl(\lambda_d\BXi^{(d)-1}_{i_d} + \BLa^{(-d)}_{i_d}\bigr)^{-1}\Bbe^{(-d)}_{i_d}~,
&\BXi^{(d)\star}_{i_d} &= \diag\left( |\Ba^{(d)\star}_{i_d}| \right)~.
\end{align}

\subsubsection{M-step for the noise parameters}

The matrices $\BPs^{(d)}$ are model parameters and are point-estimated by maximizing $\Fcal$. 
As in the matrix case, they appear only in the expected log-likelihood
\begin{align}
\bbE_Q[\ln p(\VCal\mid\{\BA\})] = -\frac12\sum_{\Bi}\left[\ln\left(2\pi\prod_d\psi^{(d)}_{i_d}\right) + \frac{R_{\Bi}}{\prod_d\psi^{(d)}_{i_d}}\right]~,
\end{align}
with the expected squared residual
\begin{align}
R_{\Bi} &\equiv \bbE_Q\left[\left(v_{\Bi}-\Bone_K^\top\left(\mathop{\ast}_d\Ba^{(d)}_{i_d}\right)\right)^2\right] \nonumber\\
&= v_{\Bi}^2 - 2v_{\Bi}\,\Bone_K^\top\left(\mathop{\ast}_d\Bmu^{(d)}_{i_d}\right) + \Bone_K^\top\left(\mathop{\ast}_d\BS^{(d)}_{i_d}\right)\Bone_K~.
\end{align}
For the quadratic term we used
\begin{align}
\bbE_Q\left[\left(\sum_k\prod_d a^{(d)}_{i_dk}\right)^2\right] = \sum_{k,l}\prod_d\bbE_Q\left[a^{(d)}_{i_dk}a^{(d)}_{i_dl}\right] = \sum_{k,l}\prod_d\left(\BS^{(d)}_{i_d}\right)_{kl}~,
\end{align}
where $\BS^{(d)}_{i_d}\equiv\bbE_{Q}\big[\Ba^{(d)}_{i_d}\Ba^{(d)\top}_{i_d}\big]=\BSi^{(d)}_{i_d}+\Bmu^{(d)}_{i_d}\Bmu^{(d)\top}_{i_d}$, and the expectation factorizes over modes by the mean-field assumption. 
Since $\psi^{(d)}_{i_d}$ enters only the $F_d$ entries of slice $i_d$, setting the derivative of the expected log-likelihood to zero, at fixed noise of the other modes, gives
\begin{align}
\label{eq:psi_update_tensor}
\psi^{(d)\star}_{i_d} &= \frac{R^{(d)}_{i_d}}{F_d}~, &
R^{(d)}_{i_d} &\equiv \sum_{\Bi\,:\,i_d\text{ fixed}}\frac{R_{\Bi}}{\prod_{d'\neq d}\psi^{(d')}_{i_{d'}}}~,
\end{align}
where $R^{(d)}_{i_d}$ is the expected squared residual of slice $i_d$, weighted by the noise of the other modes.
It can be computed directly without forming the individual $R_{\Bi}$, by
\begin{align}
R^{(d)}_{i_d} &= \Bv^{(d)\top}_{i_d}\big(\BPs^{(-d)}\big)^{-1}\Bv^{(d)}_{i_d} - 2\,\Bmu^{(d)\top}_{i_d}\BM^{(-d)\top}\big(\BPs^{(-d)}\big)^{-1}\Bv^{(d)}_{i_d} + \tr\Big(\BS^{(d)}_{i_d}\mathop{\ast}_{d'\neq d}\BG^{(d')}\Big)~,
\end{align}
\subsubsection{Symmetry transformation}
\label{sec:symmetry_tensor}

For $D\geq3$, 
the only transformations $\BA^{(d)}\to\BA^{(d)}\BC_d$ that leave the likelihood invariant for all values of the factors are the rescalings of the units across modes, up to permutations, 
i.e.\ $\BC_d=\diag(c_{d1},\dots,c_{dK})$. 
The symmetry group is thus abelian,
\begin{align}
G = \Big\{(\BC_1,\dots,\BC_D) \;\Big|\; \BC_d=\diag(c_{d1},\dots,c_{dK}),\ c_{dk}>0,\ \prod_{d=1}^D c_{dk}=1\Big\}~,
\end{align}
acting as $\BA^{(d)}\to\BA^{(d)}\BC_d$. Since the $\BC_d$ are diagonal and positive, $Q_{\BC}$ remains Gaussian, with full or diagonal covariances, and the sign of rectified means is preserved, so that $G_{\Qcal}=G$.
As in the matrix case, with $n_d\in\{N_d,0\}$ for variational or point-estimated modes and $\pi_d\in\{0,1\}$ for the presence of a prior,
\begin{align}
\phi_Q(\{\BC_d\}) = \sum_{d=1}^D\left[n_d\ln|\det\BC_d| + \pi_d\,\bbE_Q\left[\ln\frac{p(\BA^{(d)}\BC_d)}{p(\BA^{(d)})}\right]\right]~,
\end{align}
which for $D=2$, $\BC_1=\BC$ and $\BC_2=(\BC^{-1})^\top$, reduces to the matrix case.
The Lie algebra is $\mathfrak{g}_{\Qcal}=\{(\BX_1,\dots,\BX_D)\mid \BX_d \text{ diagonal},\ \sum_d\BX_d=\Bzero\}$, 
and % the analogue of \eqref{eq:gg_G}--\eqref{eq:gg_G_linear} is
\begin{align}
\frac{d}{d\epsilon}\phi_Q\left(\{e^{\epsilon\BX_d}\}\right)\Big|_{\epsilon=0} &= \sum_{d=1}^D\tr\left(\BG_d[Q]\,\BX_d\right)~, 
&\BG_d[Q] &= n_d\BI + \pi_d\sum_{i_d}\bbE_Q\left[\nabla\ln p(\Ba^{(d)}_{i_d})\,\Ba^{(d)\top}_{i_d}\right]~.
\end{align}

Writing $l_{dk}=\ln c_{dk}$, the constraint becomes $\sum_dl_{dk}=0$, and we maximize the Lagrangian $\phi_Q-\sum_k\nu_k\sum_dl_{dk}$,
where $\nu_k$ is the Lagrange multiplier of the constraint $\prod_d c_{dk}=1$. Since, by the derivative above at $Q_{\BC}$, $\partial\phi_Q/\partial l_{dk}=\big(\BG_d[Q_{\BC}]\big)_{kk}$, stationarity gives
\begin{align}
\big(\BG_d[Q_{\BC}]\big)_{kk} = \nu_k~, \qquad d=1,\dots,D~.
\end{align}

\paragraph{Gaussian priors.} We denote $s_{dk}\equiv\sum_{i_d}\bbE_Q\big[(a^{(d)}_{i_dk})^2\big]=\sum_{i_d}\big(\BS^{(d)}_{i_d}\big)_{kk}$, which transforms as $s_{dk}\to c_{dk}^2s_{dk}$. Then
\begin{align}
\phi_Q = \sum_{k=1}^K\sum_{d=1}^D\left[n_d\ln c_{dk} - \frac{\pi_d}{2}\left(c_{dk}^2-1\right)s_{dk}\right]~,
\end{align}
which is separable in $k$ and concave in $\ln c_{dk}$, so that the stationary point is the global maximum, determined by
\begin{align}
\label{eq:stat_symm_tensor}
n_d - \pi_d\,c_{dk}^2s_{dk} &= \nu_k~, & \prod_{d=1}^D c_{dk}&=1~.
\end{align}
If all modes have a prior, $c_{dk}^2s_{dk}=n_d-\nu_k$, and the constraint gives
\begin{align}
\prod_{d=1}^D\left(n_d-\nu_k\right) &= \gamma_k\equiv\prod_{d=1}^D s_{dk}~, & \nu_k&<\min_d n_d~,
\end{align}
with solution
\begin{align}
c^\star_{dk} = \left(\frac{n_d-\nu_k}{s_{dk}}\right)^{1/2}~.
\end{align}
If $s_{dk}=0$ in some mode, as for a component whose point-estimated factor has been rectified to zero, the component does not contribute to the likelihood, and we leave it unchanged, $c_{dk}=1$ for all $d$.

\subsubsection{Constrained optimization} 
Since, for fixed $Q_{-d}$, the ELBO in $Q(\BA^{(d)})$ is $-\KL[Q\,\|\,Q^\star(\BA^{(d)})]+\text{const}$ and $Q^\star(\BA^{(d)})$ factorizes over Gaussian rows, the rectification of any subset of modes follows exactly as in the matrix case, with $\Bmu^{(\Bh)}_i\to\Bmu^{(d)}_{i_d}$ and $\BSi^{(\Bh)}_i\to\BSi^{(d)}_{i_d}$ in \eqref{eq:KKT_conditions}. 

\section{GTFNs for Polyclustering}
\label{sec:clustering}

In this section, we discuss how the construction above can be adapted for the
purpose of cluster extraction in tensor data.
By construction \eqref{eq:model_tensor}, the observation tensor is expressed as a sum of rank-one components.
If these exhibit enough sparsity, it is natural to interpret them as clusters along each mode of the tensor, 
which we call polyclusters.\footnote{``Polyclustering'' is our own nomenclature and is not standard in the literature. 
Simultaneous clustering of rows and columns of a matrix is known as biclustering \citep{Madeira:04,Hochreiter:10}, 
and its three-way analogue as triclustering \citep{Henriques:18}. 
For tensors of general order, the terms higher-way co-clustering \citep{Papalexakis:13} 
and multiway clustering \citep{Wang:19} are used.}

In the following we describe a few modifications of the inference procedure of Section~\ref{sec:gtfn_tensor} to adapt the 
generative model for polyclustering. % their effect is assessed in Section~\ref{s:experiments}.

\subsection{Whitened priors for scale equivariance}
\label{sec:whitened_priors}

It is desirable that our fitted generative model does not depend on the scale of a data slice, 
that is, that it is equivariant under the rescaling of a slice of the data. 
To see how the current formalism behaves under such a rescaling,
let $\alpha>0$ and consider the rescaling $v_{\Bi}\to\alpha v_{\Bi}$ for all $\Bi$ with $i_d=j$. 
By rescaling $\Ba^{(d)}_j\to\alpha\Ba^{(d)}_j$ and $\psi^{(d)}_j\to\alpha^2\psi^{(d)}_j$ the likelihood in the factorization \eqref{eq:likelihood_mode_fact} transforms as
\begin{align}
\Ncal\Big(\alpha\Bv^{(d)}_j \;\Big|\; \BB^{(-d)}\alpha\Ba^{(d)}_j,\, \alpha^2\psi^{(d)}_j\BPs^{(-d)}\Big) 
&= \alpha^{-F_d}\,\Ncal\Big(\Bv^{(d)}_j \;\Big|\; \BB^{(-d)}\Ba^{(d)}_j,\, \psi^{(d)}_j\BPs^{(-d)}\Big)~,
\end{align}
where $\alpha^{-F_d}$ is the Jacobian of the change of variables $\Bv^{(d)}_j\to\alpha\Bv^{(d)}_j\in\bbR^{F_d}$. 
The likelihood is thus invariant up to a factor independent of the parameters, and 
the model with the rescaled parameters generates the rescaled data.
For the variational distribution, the push-forward of $Q(\Ba^{(d)}_j)$ under the transformation $\Ba^{(d)}_j\to\alpha\Ba^{(d)}_j$ rescales its moments, 
$\Bmu^{(d)}_j\to\alpha\Bmu^{(d)}_j$ and $\BSi^{(d)}_j\to\alpha^2\BSi^{(d)}_j$, and, in case of Laplace, also the parameters $\BXi^{(d)}_j\to\alpha\BXi^{(d)}_j$, since its optimal value is the square root of the second moments.  
Putting all together we have that under the transformation
\begin{align}
\label{eq:slice_rescaling}
\Bmu^{(d)}_j&\to\alpha\Bmu^{(d)}_j~, & \BSi^{(d)}_j&\to\alpha^2\BSi^{(d)}_j~, & \psi^{(d)}_j&\to\alpha^2\psi^{(d)}_j~, & \BXi^{(d)}_j&\to\alpha\BXi^{(d)}_j~,
\end{align}
the ELBO
\begin{align}
\label{eq:elbo_terms}
\Fcal &= \bbE_Q\big[\ln p(\VCal\mid\{\BA\},\{\BPs\})\big]
+ \sum_{d'}\sum_{i_{d'}}\bbE_Q\big[\ln p(\Ba^{(d')}_{i_{d'}})\big]
+ \sum_{d'}\sum_{i_{d'}}\mathcal{H}\big[Q(\Ba^{(d')}_{i_{d'}})\big]~,
\end{align}
changes as
\begin{align}
\label{eq:elbo_rescaling}
\Fcal' &= \Fcal-(F_d-K)\ln\alpha+\Delta_{\mathrm{prior}}~,
\end{align}
where, for the Laplace prior, $\ln p$ in \eqref{eq:elbo_terms} is replaced by the bound \eqref{eq:laplace_bound},
$p'$ denotes the prior (or bound) with its slice-$j$ parameters transformed according to \eqref{eq:slice_rescaling}, and
\begin{align}
\Delta_{\mathrm{prior}} &\equiv \bbE_Q\big[\ln p'(\alpha\Ba^{(d)}_j)-\ln p(\Ba^{(d)}_j)\big] \nonumber\\
&= \begin{cases}
-\dfrac{\alpha^2-1}{2}\,\bbE_Q\big[\|\Ba^{(d)}_j\|^2\big] & \text{Gaussian prior}~, \\[2mm]
-(\alpha-1)\,\dfrac{\lambda_d}{2}\Big(\bbE_Q\big[\Ba^{(d)\top}_j\BXi^{(d)-1}_j\Ba^{(d)}_j\big]+\tr\BXi^{(d)}_j\Big) & \text{Laplace prior}~.
\end{cases}
\end{align}
The first two contributions of \eqref{eq:elbo_rescaling} are constants, independent of $Q$ and of the noise parameters; if mode $d$ is point-estimated, the entropy term is absent and $-(F_d-K)\ln\alpha$ is replaced by $-F_d\ln\alpha$. 
The fit is therefore equivariant if and only if $\Delta_{\mathrm{prior}}$ is a constant as well, which is a condition on the prior alone.

\paragraph{Whitened priors.} To restore the equivariance, we expand the class of priors we consider, and we allow the prior to depend on the noise level of each slice. 
Concretely, we place the priors on the factors measured in units of the noise standard deviation of their slice, $\Ba^{(d)}_{i_d}/\big(\psi^{(d)}_{i_d}\big)^{1/2}$, that is
\begin{align}
\label{eq:whitened_priors}
p\big(\Ba^{(d)}_{i_d}\big) &= \Ncal\big(\Bzero, \psi^{(d)}_{i_d}\BI\big)~, &
p\big(\Ba^{(d)}_{i_d}\big) &= \left(\frac{\lambda_d}{2\big(\psi^{(d)}_{i_d}\big)^{1/2}}\right)^{K}\exp\left(-\frac{\lambda_d}{\big(\psi^{(d)}_{i_d}\big)^{1/2}}\big\|\Ba^{(d)}_{i_d}\big\|_1\right)~,
\end{align}
for the Gaussian \citep{Zellner:86} and the Laplace case \citep{Park:08,Hans:09}, respectively.
With the whitened priors \eqref{eq:whitened_priors}, rescaling a slice as in \eqref{eq:slice_rescaling} shifts the ELBO only by an additive constant, $\Fcal' = \Fcal - F_d\ln\alpha$ if mode $d$ is variational and $\Fcal' = \Fcal - (F_d+K)\ln\alpha$ if it is point-estimated, making the objective equivariant under slice-wise rescaling \citep{Stadler:10,Sun:12}.

\paragraph{Updates.} Here we briefly describe how the optimization steps of Section~\ref{sec:gtfn_tensor} are modified under the whitened priors. 
The E-step is identical to the previous one with $\BI\to\BI/\psi^{(d)}_{i_d}$ in the Gaussian case and $\lambda_d\to\lambda_d/\big(\psi^{(d)}_{i_d}\big)^{1/2}$ in the Laplace case.
For instance, in the Gaussian case, % since $\psi^{(d)}_{i_d}\BLa^{(-d)}_{i_d}=\mathop{\ast}_{d'\neq d}\BG^{(d')}$ does not depend on $i_d$,
we have
\begin{align}
\BSi^{(d)}_{i_d} &= \psi^{(d)}_{i_d}\Big(\BI+\mathop{\ast}_{d'\neq d}\BG^{(d')}\Big)^{-1}~, &
\Bmu^{(d)}_{i_d} &= \Big(\BI+\mathop{\ast}_{d'\neq d}\BG^{(d')}\Big)^{-1}\BM^{(-d)\top}\big(\BPs^{(-d)}\big)^{-1}\Bv^{(d)}_{i_d}~.
\end{align}
Similarly, in the Laplace case,
\begin{align}
\BSi^{(d)}_{i_d} &= \psi^{(d)}_{i_d}\Big(\lambda_d\big(\psi^{(d)}_{i_d}\big)^{1/2}\BXi^{(d)-1}_{i_d}+\mathop{\ast}_{d'\neq d}\BG^{(d')}\Big)^{-1}~, \nonumber\\
\Bmu^{(d)}_{i_d} &= \Big(\lambda_d\big(\psi^{(d)}_{i_d}\big)^{1/2}\BXi^{(d)-1}_{i_d}+\mathop{\ast}_{d'\neq d}\BG^{(d')}\Big)^{-1}\BM^{(-d)\top}\big(\BPs^{(-d)}\big)^{-1}\Bv^{(d)}_{i_d}~,
\end{align}
while the update \eqref{eq:Xi_star} of $\BXi^{(d)}_{i_d}$ is unchanged. % , since the optimum of the bound \eqref{eq:laplace_bound} does not depend on the rate.

Since the priors now depend on the noise, they contribute to the M-step for $\BPs^{(d)}$. 
Denoting by $R^{(d)}_{i_d}\equiv\sum_{\Bi\,:\,i_d\text{ fixed}}R_{\Bi}\big/\prod_{d'\neq d}\psi^{(d')}_{i_{d'}}$ the expected squared residual of slice $i_d$, weighted by the noise of the other modes, maximizing $\Fcal$ gives
\begin{align}
\psi^{(d)}_{i_d} &= \frac{R^{(d)}_{i_d}+\sum_k\bbE_Q\big[(a^{(d)}_{i_dk})^2\big]}{F_d+K}
\end{align}
in the Gaussian case. In the Laplace case, with the bound \eqref{eq:laplace_bound} at its optimum \eqref{eq:Xi_star}, $u=\big(\psi^{(d)}_{i_d}\big)^{-1/2}$ maximizes $(F_d+K)\ln u-\frac12R^{(d)}_{i_d}u^2-\lambda_d\,b^{(d)}_{i_d}u$, with $b^{(d)}_{i_d}\equiv\sum_k\xi^{(d)}_{i_dk}$, i.e.
\begin{align}
\big(\psi^{(d)}_{i_d}\big)^{-1/2} &= \frac{-\lambda_db^{(d)}_{i_d}+\Big(\big(\lambda_db^{(d)}_{i_d}\big)^2+4R^{(d)}_{i_d}(F_d+K)\Big)^{1/2}}{2R^{(d)}_{i_d}}~.
\end{align}
The symmetry transformation of Section~\ref{sec:symmetry_tensor} carries over with the statistics of each slice weighted by its noise, e.g.\ $s_{dk}=\sum_{i_d}\bbE_Q\big[(a^{(d)}_{i_dk})^2\big]/\psi^{(d)}_{i_d}$ in the Gaussian case.

\subsection{Correlation-weighted rectification}
\label{sec:margin}

For polyclustering, we want the factors to be not only non-negative, but also sparse, so that the support of each component is well defined.
The rectification \eqref{eq:KKT_projection} enforces non-negativity, but it sets an entry to zero only if its conditional mean is negative, so that entries whose mean is positive but small compared to their posterior uncertainty are kept.
We therefore modify the rectification so that an entry is kept only if it is significantly positive.
In the following we consider a slice $i_d$ of a variational mode $d$ and drop the indices, $\Bmu\equiv\Bmu^{(d)}_{i_d}$, $\BSi\equiv\BSi^{(d)}_{i_d}$.

\paragraph{Lasso rectification.} We add to the projection \eqref{eq:KKT_projection} a linear penalty on the non-negative mean, i.e.\ an $\ell_1$ penalty, with each entry measured in units of its conditional posterior standard deviation,
\begin{align}
\label{eq:margin_lasso}
\Bm &= \arg\min_{\Bm\geq\Bzero}\left[\frac12\big(\Bm-\Bmu\big)^\top\BSi^{-1}\big(\Bm-\Bmu\big)+\theta\sum_{k}\frac{m_k}{\tilde\sigma_k}\right]~, &
\tilde\sigma_k &\equiv\Big(\big(\BSi^{-1}\big)_{kk}\Big)^{-1/2}~,
\end{align}
where $\theta\geq0$ is a hyperparameter shared by all modes, and the covariance is left unchanged.
Here $\tilde\sigma_k$ is the standard deviation of $a_k$ under $\Ncal(\Bmu,\BSi)$ conditioned on the other $K-1$ entries, and for $\theta=0$ we recover \eqref{eq:KKT_projection}.
Problem \eqref{eq:margin_lasso} is a strictly convex non-negative lasso, and its unique solution is characterized by the fixed-point conditions
\begin{align}
\label{eq:margin_fixed_point}
m_k &= \max\big(0,\tilde\mu_k-\theta\tilde\sigma_k\big)~, &
\tilde\mu_k &\equiv \mu_k-\tilde\sigma_k^2\sum_{l\neq k}\big(\BSi^{-1}\big)_{kl}\big(m_l-\mu_l\big)~,
\end{align}
where $\tilde\mu_k$ is the conditional mean of $a_k$ given $a_l=m_l$ for $l\neq k$.
Thus, an entry is kept only if its conditional mean, given the other rectified entries, exceeds $\theta$ conditional standard deviations, and the entries that are kept are shrunk by $\theta\tilde\sigma_k$, while, as for the projection, clamping an entry to zero shifts the conditional means of the entries correlated with it.
The solution can be computed by cycling over $k$ with \eqref{eq:margin_fixed_point}, each step minimizing \eqref{eq:margin_lasso} exactly in $m_k$.
Since the penalty is measured in units of the posterior uncertainty, the rectification preserves the equivariance of Section~\ref{sec:whitened_priors}: under \eqref{eq:slice_rescaling}, $\Bmu\to\alpha\Bmu$ and $\BSi\to\alpha^2\BSi$, so that \eqref{eq:margin_lasso} is mapped into itself with $\Bm\to\alpha\Bm$.

\paragraph{Coordinate-wise rectification.} A simpler heuristic is obtained by neglecting the correlations between the entries, i.e.\ by replacing $\BSi$ in \eqref{eq:margin_lasso} by its diagonal. The problem then decouples, $\tilde\mu_k\to\mu_k$ and $\tilde\sigma_k\to\sigma_k$, and the rectification is applied coordinate-wise to the shifted target,
\begin{align}
\label{eq:margin}
m_k &= \max\big(0,t_k\big)~, & t_k &= \mu_k-\theta\,\sigma_k~, & \sigma_k&\equiv\big(\Sigma_{kk}\big)^{1/2}~,
\end{align}
since, for each coordinate,
\begin{align}
\max\big(0,\mu-\theta\sigma\big) = \arg\min_{m\geq0}\left[\frac{(m-\mu)^2}{2\sigma^2}+\frac{\theta}{\sigma}\,m\right]~.
\end{align}
For diagonal $\BSi$ the two rectifications coincide. In general, the coordinate-wise rectification does not shift the entries that are kept according to their correlations with the ones clamped to zero, and it uses the marginal standard deviations $\sigma_k\geq\tilde\sigma_k$, so that it thresholds more strongly.
Applying instead the projection \eqref{eq:KKT_projection} to the shifted target $\Bt$ corresponds to \eqref{eq:margin_lasso} with the weights $1/\tilde\sigma_k$ replaced by $\big(\BSi^{-1}\Bsi\big)_k$, with $\Bsi=(\sigma_1,\dots,\sigma_K)^\top$, which are not guaranteed to be positive.

\paragraph{Point estimates.} If mode $d$ is point-estimated, $\BSi=\Bzero$ and the shifted rectification above is not defined.
However, with the whitened Laplace prior \eqref{eq:whitened_priors}, the non-negative MAP estimate of the slice is itself the solution of a non-negative lasso,
\begin{align}
\Ba^{\star} &= \arg\min_{\Ba\geq\Bzero}\left[\frac12\big(\Ba-\hat\Bmu\big)^\top\BLa\big(\Ba-\hat\Bmu\big)+\frac{\lambda_d}{\psi^{1/2}}\sum_k a_k\right]~, &
\hat\Bmu&\equiv\BLa^{-1}\Bbe~,
\end{align}
with $\BLa\equiv\BLa^{(-d)}_{i_d}$, $\Bbe\equiv\Bbe^{(-d)}_{i_d}$ and $\psi\equiv\psi^{(d)}_{i_d}$, where $\Ncal\big(\hat\Bmu,\BLa^{-1}\big)$ is the conditional posterior of the slice under a flat prior, i.e.\ the Gaussian approximation given by the curvature of the expected log-likelihood.
We use it to define the conditional standard deviations $\tilde\sigma_k\equiv\big(\Lambda_{kk}\big)^{-1/2}$, and shift the rectification as in \eqref{eq:margin_lasso},
\begin{align}
\label{eq:margin_point}
\Ba^{\star} &= \arg\min_{\Ba\geq\Bzero}\left[\frac12\big(\Ba-\hat\Bmu\big)^\top\BLa\big(\Ba-\hat\Bmu\big)+\sum_k\Big(\frac{\lambda_d}{\psi^{1/2}}+\frac{\theta}{\tilde\sigma_k}\Big)a_k\right]~,
\end{align}
whose fixed-point conditions read
\begin{align}
a^\star_k &= \max\Big(0,\tilde\mu_k-\frac{\lambda_d}{\psi^{1/2}}\,\tilde\sigma_k^2-\theta\tilde\sigma_k\Big)~, &
\tilde\mu_k &\equiv \hat\mu_k-\tilde\sigma_k^2\sum_{l\neq k}\Lambda_{kl}\big(a^\star_l-\hat\mu_l\big)~.
\end{align}
An entry is thus kept only if its conditional least-squares estimate exceeds the shrinkage of the prior, $\lambda_d\psi^{-1/2}\tilde\sigma_k^2$, plus $\theta$ conditional standard deviations.
For $\theta=0$, \eqref{eq:margin_point} is the exact non-negative MAP estimate, which the coordinate-wise rectification of $\hat\Bmu$ would not reproduce, and we therefore always use the form \eqref{eq:margin_point} for point-estimated modes.
Since $\BLa\propto1/\psi$, $\tilde\sigma_k\propto\psi^{1/2}$ and the equivariance is preserved as in the variational case.
With a whitened Gaussian prior, $\BLa$ is replaced by $\BLa+\BI/\psi$ and the term in $\lambda_d$ is absent.

As in Section~\ref{sec:constrained_2d}, the rectified means $\Bm^{(d)}_{i_d}$ (or $\Ba^\star$) replace $\Bmu^{(d)}_{i_d}$ in all subsequent updates. For $\theta=0$, the rectification is the exact maximizer of the ELBO under the non-negativity constraint, and variational EM remains monotone. For $\theta>0$, and for the coordinate-wise rectification with non-diagonal $\BSi$, the rectified update is no longer the constrained maximizer of the ELBO, so the ELBO is not guaranteed to increase at every iteration; the shift trades this guarantee for well-defined supports.

\subsection{Warm-up}
\label{sec:warmup}

Finally, we do not apply the prior rates and the rectification shift at full strength from the start, but increase them over the first $T_{\mathrm{w}}$ iterations, replacing at iteration $t=1,2,\dots$
\begin{align}
\label{eq:warmup}
\lambda_d&\to s_t\lambda_d~, & \theta&\to s_t\theta~, & s_t&=\min\left(1,\frac{t}{T_{\mathrm{w}}}\right)^2~.
\end{align}
For Gaussian priors, which have no rate, only $\theta$ is increased.
Since the objective changes with $s_t$, the ELBO is not guaranteed to increase during the warm-up, $t<T_{\mathrm{w}}$.
The main motivation is that % By \eqref{eq:model_tensor}, a component contributes to the data only through the product of its factors in all modes. If, in the first iterations, when the factors are still far from their final values, the prior and the margin set the means of a component to zero in one mode, then $\big(\Bbe^{(-d')}_{i_{d'}}\big)_k=0$ in all other modes $d'$. The component is then only driven indirectly, through its correlations with the other components, and tends to remain inactive.
increasing the sparsity gradually lets the components first fit the data, and then become sparse, analogously to the 
warm-up of the KL term used to keep units active in variational autoencoders \citep{Sonderby:16}.

\section{Experiments}
\label{s:experiments}

In this section we test our construction on both synthetic and real-data benchmarks, focusing on the extraction of clusters in high-dimensional data ($D=2,3,4,5$). 
On real data, where cluster memberships are unknown, we ask whether the recovered structures are consistent with assay controls in a PGK2 affinity screen.

\begin{table}[t!]
\caption{Consensus on the FABIA benchmark (mean and standard deviation over the held-out datasets 21--100 of every suite; $K=13$, FABIA read-out). FABIA: published values over all 100 datasets \citep{Clevert:17bioinfo}. RFN: re-implementation with the published settings and the same read-out as the GTFNs. Hybrid: signed gene loadings ($\theta=0.5$, $\lambda=10$). Bottom row: paired Wilcoxon $p$-value of the hybrid GTFN against RFN ($n=80$).}
\label{tab:fabia_biclustering}
\vspace*{4pt}
\centering
\small
\begin{tabular*}{\textwidth}{@{\extracolsep{\fill}}lcccc@{}}
\toprule
& \textbf{Multiplicative} & \multicolumn{3}{c}{\textbf{Additive}} \\
\cmidrule(lr){2-2} \cmidrule(lr){3-5}
\textbf{Method} & \texttt{mult} & \texttt{M1} ($\mu=0$) & \texttt{M2} ($\mu=2$) & \texttt{M3} ($\mu=4$) \\
\midrule
FABIA (published) & 0.48 (0.01) & 0.11 (0.06) & 0.20 (0.08) & 0.48 (0.10) \\
RFN & \textbf{0.63} (0.05) & 0.20 (0.09) & 0.36 (0.10) & 0.59 (0.09) \\
\midrule
GTFN, hybrid (signed) & 0.62 (0.06) & \textbf{0.21} (0.10) & \textbf{0.37} (0.11) & \textbf{0.61} (0.10) \\
GTFN, Laplace & 0.25 (0.05) & 0.17 (0.10) & 0.34 (0.11) & 0.54 (0.13) \\
GTFN, Gaussian & 0.20 (0.05) & 0.13 (0.08) & 0.23 (0.09) & 0.42 (0.14) \\
\midrule
$p$: hybrid vs.\ RFN & $0.15$ & $0.32$ & $1.1\times10^{-2}$ & $9.3\times10^{-4}$ \\
\bottomrule
\end{tabular*}
\end{table}

\paragraph{Recovery metric.} In the synthetic benchmarks, we use the consensus score \citep{Hochreiter:10} because it measures the recovery of cluster memberships rather than the fit to the observations:
\begin{align}
\label{eq:consensus}
\mathrm{CS}&=\frac{1}{\max(p,\hat p)}\max_{\pi}\sum_{k=1}^{\min(p,\hat p)}J\big(\hat{\mathcal{S}}_k,\mathcal{S}_{\pi(k)}\big)~, & 
J(\mathcal{A},\mathcal{B})&=\frac{|\mathcal{A}\cap\mathcal{B}|}{|\mathcal{A}\cup\mathcal{B}|}~,
\end{align}
where $\mathcal{S}_1,\dots,\mathcal{S}_p$ are the planted clusters and $\hat{\mathcal{S}}_1,\dots,\hat{\mathcal{S}}_{\hat p}$ the extracted clusters. The Hungarian algorithm finds the one-to-one matching with the highest total Jaccard overlap. Normalizing by the larger cluster count penalizes both missed and extra clusters. We use two-sided paired Wilcoxon signed-rank tests to compare methods on the same test datasets.

\paragraph{Models.} We test three GTFN models, which differ in their priors and in which modes they treat variationally:
\begin{itemize}
\item \emph{Hybrid}: the largest mode (the sample mode for $D=2$) is variational with a Gaussian prior. The other modes are point-estimated with Laplace rate $\lambda$ and the shifted rectification \eqref{eq:margin_point}; on these modes the product of the noise variances is fixed to one.
\item \emph{Laplace}: all modes are variational with Laplace priors of rate $\lambda$.
\item \emph{Gaussian}: all modes are variational with Gaussian priors, leaving only the rectification shift $\theta$ to tune.
\end{itemize}
We remark that these are just some standard choices, and we expect that generally GTFNs will unfold their full potential
through the flexibility of adapting priors and variational treatments to the specific structure of the data at hand.

Unless stated otherwise, all three use whitened priors, learn separable noise variances, warm up the sparsity terms over $T_{\mathrm{w}}=20$ iterations, and apply the symmetry transformation once per iteration. We select the hyperparameters and the variational rectification rule (lasso \eqref{eq:margin_lasso}, coordinate-wise \eqref{eq:margin}, or projection \eqref{eq:KKT_projection} of the shifted target) on validation data. Clusters are read off the support of the rectified factors unless a separate read-out is specified.

\subsection{Biclustering}
\label{sec:exp_biclustering}

The FABIA benchmark \citep{Hochreiter:10,Clevert:17bioinfo} contains four suites of 100 synthetic gene-expression matrices, each with $1{,}000$ genes, $100$ samples, and $10$ planted biclusters. One suite combines gene and sample effects multiplicatively; the other three use additive signals with different offsets (Table~\ref{tab:fabia_biclustering}). We standardize each gene, fit $K=13$ components, and select hyperparameters on the first 20 matrices of each suite before scoring the remaining matrices.

\begin{table}[t!]
\caption{Mean consensus on the synthetic count tensors ($50$ test tensors per setting). GTFN: rectification and hyperparameters selected on the 3D validation tensors (hybrid: lasso; Laplace and Gaussian: coordinate-wise). Bottom row: largest paired Wilcoxon $p$-value of the three GTFNs against the best baseline of the column ($n=50$).}
\label{tab:tensor_polyclustering}
\vspace*{4pt}
\centering
\small
\begin{tabular*}{\textwidth}{@{\extracolsep{\fill}}lcccccc@{}}
\toprule
& \multicolumn{4}{c}{\textbf{3D}} & \textbf{4D} & \textbf{5D} \\
\cmidrule(lr){2-5} \cmidrule(lr){6-6} \cmidrule(lr){7-7}
\textbf{Method} & \textbf{Weak} & \textbf{Moderate} & \textbf{Strong} & \textbf{Additive} & & \\
\midrule
$\delta$-TRIMAX & 0.067 & 0.068 & 0.069 & 0.068 & --- & --- \\
Tucker-3 & 0.115 & 0.123 & 0.132 & 0.120 & --- & --- \\
CP-APR & 0.402 & 0.415 & 0.427 & 0.405 & 0.392 & 0.507 \\
CP-ALS & 0.598 & 0.650 & 0.668 & 0.596 & 0.579 & 0.504 \\
Sparse CP-HALS & 0.785 & 0.863 & 0.870 & 0.834 & 0.780 & 0.627 \\
\midrule
GTFN, hybrid & \textbf{0.999} & \textbf{1.000} & 0.986 & 0.995 & \textbf{0.855} & 0.974 \\
GTFN, Laplace & 0.994 & 0.999 & \textbf{0.997} & \textbf{1.000} & 0.852 & \textbf{0.996} \\
GTFN, Gaussian & 0.989 & 0.996 & 0.996 & \textbf{1.000} & \textbf{0.855} & 0.989 \\
\midrule
$p$: GTFN vs.\ best baseline & $4.4{\times}10^{-9}$ & $4.1{\times}10^{-7}$ & $3.4{\times}10^{-6}$ & $2.2{\times}10^{-8}$ & $9.1{\times}10^{-5}$ & $9.5{\times}10^{-8}$ \\
\bottomrule
\end{tabular*}
\end{table}

Small non-zero loadings are common in these dense, noisy matrices, so we use the same FABIA read-out for RFN and GTFN rather than interpreting every non-zero entry as a member. The read-out uses a threshold of $0.5$, requires at least $5$ genes and $3$ samples, and scores the $10$ highest-energy components.

A bicluster can contain both up- and down-regulated genes. We therefore allow signed gene loadings in the hybrid model, using a two-sided Laplace prior and a shifted rectification of the loading magnitude; the point-mode update is solved by coordinate descent. The signed hybrid matches RFN on the multiplicative suite and improves on it in the two additive suites with positive offsets. The fully non-negative variants lag most on the multiplicative suite, consistent with their inability to represent opposite gene responses within a single component.

\subsection{Polyclustering}
\label{sec:exp_polyclustering}

To mimic affinity selections of combinatorial libraries, we add structured enrichment to a sparse Poisson background. Each planted polycluster has a Cartesian support $\mathcal{S}_k=S_{1k}\times\cdots\times S_{Dk}$, with randomly selected members and positive loadings $u_{dk}(i_d)$ on its support and zero elsewhere. Overlapping clusters contribute to the same Poisson rate:
\begin{equation}
\label{eq:synthetic_data}
\begin{split}
v_{\Bi} &= \ln\big(1+r_{\Bi}\big)~,\qquad r_{\Bi}\sim\mathrm{Poisson}\Big(\lambda_{\mathrm{bg}}+s\sum_{k=1}^{p}f_k(\Bi)\Big)~,\\
f_k(\Bi) &= \begin{cases}\prod_{d}u_{dk}(i_d) & \text{multiplicative}~,\\ \mathbf{1}[\Bi\in\mathcal{S}_k]\sum_{d}u_{dk}(i_d) & \text{additive}~,\end{cases}
\end{split}
\end{equation}
where $\lambda_{\mathrm{bg}}=0.04$ and $v_{\Bi}$ is the log-compressed observation. In 3D ($80\times8\times80$, $p=6$, $K=15$), we vary the strength of the multiplicative signal ($s\in\{0.4,1,2.5\}$) and use an additive signal ($s=1$) to test whether the model recovers the same kind of support when the signal no longer factorizes. The 4D ($30\times10\times10\times30$, $p=6$, $K=15$) and 5D ($12\times6\times6\times6\times12$, $p=3$, $K=8$) multiplicative suites test whether the settings selected in 3D transfer to higher orders.

\begin{table}[t!]
\caption{Mean consensus on the strong-overlap suite ($n=50$, $80\times3\times80$) and on the geometry suite ($n=20$, $80^3$; overall and split into lines, planes and cubes). 
For each suite, the settings of all methods %(rectification shift $\theta$ and $\lambda$ for the GTFNs; thresholds, sparsity coefficients, $\delta$ and initializations for the baselines) 
are selected on $10$ separate validation tensors. 
Bottom row: largest paired Wilcoxon $p$-value of the three GTFNs against the best baseline of the column. % ($n=50$ and $n=20$); on cubes, all GTFNs and Sparse CP-HALS reach $1.000$ on every tensor.
}
\label{tab:polycluster_types}
\vspace*{4pt}
\centering
\small
\begin{tabular*}{\textwidth}{@{\extracolsep{\fill}}lccccc@{}}
\toprule
& \textbf{Strong overlap} & \multicolumn{4}{c}{\textbf{3D geometry}} \\
\cmidrule(lr){2-2} \cmidrule(lr){3-6}
\textbf{Method} & & \textbf{Overall} & \textbf{Lines} & \textbf{Planes} & \textbf{Cubes} \\
\midrule
$\delta$-TRIMAX & 0.055 & 0.013 & 0.001 & 0.012 & 0.025 \\
Tucker-3 & 0.081 & 0.000 & 0.000 & 0.000 & 0.000 \\
CP-APR & 0.420 & 0.429 & 0.428 & 0.427 & 0.433 \\
CP-ALS & 0.661 & 0.760 & 0.756 & 0.758 & 0.765 \\
Sparse CP-HALS & 0.879 & 0.874 & 0.632 & 0.990 & \textbf{1.000} \\
\midrule
GTFN, hybrid & 0.985 & \textbf{0.987} & \textbf{0.960} & \textbf{1.000} & \textbf{1.000} \\
GTFN, Laplace & \textbf{0.991} & 0.983 & 0.950 & \textbf{1.000} & \textbf{1.000} \\
GTFN, Gaussian & 0.983 & 0.983 & 0.950 & \textbf{1.000} & \textbf{1.000} \\
\midrule
$p$: GTFN vs.\ best baseline & $7.9{\times}10^{-7}$ & $1.3{\times}10^{-4}$ & $2.9{\times}10^{-4}$ & $0.32$ & --- \\
\bottomrule
\end{tabular*}
\end{table}

We compare the three GTFNs with non-negative CP-ALS \citep{Kolda:09}, Sparse CP-HALS and Tucker-3 \citep{Tucker:66} as implemented in TensorLy \citep{kossaifi2019tensorly}, CP-APR \citep{Chi:12}, and $\delta$-TRIMAX \citep{Bhar:13}. Settings are selected on the same $10$ validation tensors per 3D setting, including applicable thresholds, sparsity coefficients and initializations for the baselines. The selected settings are used unchanged in 4D and 5D, and all applicable methods are evaluated on the same $50$ test tensors per setting. GTFN uses exact positive support, without a separate threshold.

All three GTFNs outperform the baselines and recover the planted supports nearly perfectly in 3D and 5D (Table~\ref{tab:tensor_polyclustering}). This holds even in the additive setting: accurate membership recovery does not require the model to reproduce how signal varies within a cluster. The lower 4D consensus has a different explanation. Without centring, the models fit the background as an extra full-tensor component. Consensus penalizes this extra component even when the planted clusters are recovered, giving a ceiling of $6/7$ when six planted clusters are found alongside it.

On two further 3D suites, one with strong overlap and one with lines, planes and cubes, with all settings selected per suite (Table~\ref{tab:polycluster_types}), all three GTFNs outperform the best baseline, Sparse CP-HALS, under strong overlap 
and on the geometry suite, mainly because they recover the lines that the baselines largely miss, while planes and cubes are recovered (almost) perfectly by the GTFNs and Sparse CP-HALS.

\subsection{Ablation}
\label{sec:exp_ablation}

We remove whitening, the rectification shift ($\theta=0$), warm-up, and the symmetry transformation one at a time from the models of Table~\ref{tab:tensor_polyclustering}. For the hybrid, we also replace the lasso rectification with the coordinate-wise one. We retune the remaining hyperparameters on the original validation tensors only when the change affects their meaning (whitening, rectification shift, or rectification rule). On the same test tensors, we track consensus for support recovery and iteration count for convergence (Table~\ref{tab:component_ablation}).

\begin{table}[t!]
\caption{Leave-one-out ablation of the components of the GTFN updates (mean consensus on the $50$ test tensors per setting). Full: the models of Table~\ref{tab:tensor_polyclustering}. $\theta,\lambda$: hyperparameters, selected again on the 3D validation tensors when the removed component changes their meaning. It.: median number of iterations over all settings (limit $2000$). $^\downarrow$, $^\uparrow$: significantly lower or higher consensus than the full model (paired Wilcoxon test, $p<0.01$, $n=50$).}
\label{tab:component_ablation}
\vspace*{4pt}
\centering
\small
\setlength{\tabcolsep}{3.5pt}
\begin{tabular*}{\textwidth}{@{\extracolsep{\fill}}llcccccccccc@{}}
\toprule
& & & & \multicolumn{4}{c}{\textbf{3D}} & \textbf{4D} & \textbf{5D} & \\
\cmidrule(lr){5-8} \cmidrule(lr){9-9} \cmidrule(lr){10-10}
\textbf{Model} & \textbf{Removed} & $\theta$ & $\lambda$ & \textbf{Weak} & \textbf{Moderate} & \textbf{Strong} & \textbf{Additive} & & & \textbf{It.} \\
\midrule
Hybrid & --- (full) & 7 & 0.05 & 0.999 & 1.000 & 0.986 & 0.995 & 0.855 & 0.974 & 37 \\
 & whitening & 7 & 0.05 & 0.999 & 1.000 & 0.990 & 0.995 & 0.855 & 0.974 & 38 \\
 & shift & 0 & 420 & 0.238$^\downarrow$ & 0.255$^\downarrow$ & 0.255$^\downarrow$ & 0.251$^\downarrow$ & 0.307$^\downarrow$ & 0.309$^\downarrow$ & 30 \\
 & lasso (coord.-wise) & 4 & 100 & 0.987$^\downarrow$ & 0.984$^\downarrow$ & 0.982$^\downarrow$ & 0.986$^\downarrow$ & 0.887$^\uparrow$ & 0.813$^\downarrow$ & 34 \\
 & warm-up & 7 & 0.05 & 0.073$^\downarrow$ & 0.479$^\downarrow$ & 0.759$^\downarrow$ & 0.150$^\downarrow$ & 0.126$^\downarrow$ & 0.107$^\downarrow$ & 14 \\
 & symmetry & 7 & 0.05 & 0.973 & 0.997 & 1.000 & 1.000 & 0.930$^\uparrow$ & 0.984 & 2000 \\
\midrule
Laplace & --- (full) & 6 & 5 & 0.994 & 0.999 & 0.997 & 1.000 & 0.852 & 0.996 & 38 \\
 & whitening & 6 & 5 & 0.994 & 0.999 & 0.992 & 0.996 & 0.849 & 0.996 & 35 \\
 & shift & 0 & 14 & 0.011$^\downarrow$ & 0.011$^\downarrow$ & 0.010$^\downarrow$ & 0.010$^\downarrow$ & 0.009$^\downarrow$ & 0.050$^\downarrow$ & 63 \\
 & warm-up & 6 & 5 & 0.680$^\downarrow$ & 0.759$^\downarrow$ & 0.714$^\downarrow$ & 0.743$^\downarrow$ & 0.666$^\downarrow$ & 0.581$^\downarrow$ & 23 \\
 & symmetry & 6 & 5 & 0.985 & 0.949$^\downarrow$ & 0.899$^\downarrow$ & 0.970$^\downarrow$ & 0.857 & 0.996 & 2000 \\
\midrule
Gaussian & --- (full) & 6.5 & --- & 0.989 & 0.996 & 0.996 & 1.000 & 0.855 & 0.989 & 36 \\
 & whitening & 6 & --- & 0.996 & 0.995 & 0.996 & 0.991 & 0.853 & 0.907$^\downarrow$ & 35 \\
 & shift & 0 & --- & 0.012$^\downarrow$ & 0.013$^\downarrow$ & 0.013$^\downarrow$ & 0.013$^\downarrow$ & 0.008$^\downarrow$ & 0.041$^\downarrow$ & 66 \\
 & warm-up & 6.5 & --- & 0.660$^\downarrow$ & 0.732$^\downarrow$ & 0.691$^\downarrow$ & 0.703$^\downarrow$ & 0.622$^\downarrow$ & 0.416$^\downarrow$ & 21 \\
 & symmetry & 6.5 & --- & 0.963 & 0.986 & 0.990 & 0.993 & 0.855 & 0.998 & 1288 \\
\bottomrule
\end{tabular*}
\end{table}

\textbf{Sparsity and warm-up.} Removing the rectification shift leaves small positive means in the support. Because support is a Cartesian product, even modest over-inclusion in each mode produces an oversized polycluster. Removing warm-up causes the opposite failure: applying full shrinkage to random initial factors deletes components before they can fit the data. Thus the shift determines which memberships survive, while warm-up gives components time to form. For the hybrid, lasso rectification usually improves recovery over the coordinate-wise one, with the clearest gain in 5D; 4D is the exception.

\begin{figure}[t!]
\centering
\includegraphics[width=0.9\textwidth]{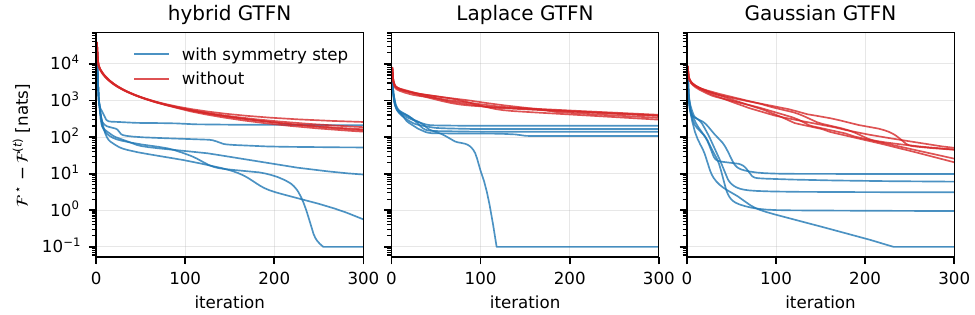}
\caption{ELBO gap $\Fcal^\star-\Fcal^{(t)}$ along variational EM with (blue) and without (red) the symmetry transformation, for five initializations on one moderate 3D tensor ($K=15$, no rectification, $\theta=0$, $\lambda=1$ for the Laplace priors). $\Fcal^\star$ is the largest ELBO reached by any run of the same model; runs with the symmetry transformation plateau at different local optima.}
\label{fig:elbo_symmetry}
\end{figure}

\textbf{Symmetry transformation.} 
We observe that the inclusion of the symmetry step leads to faster convergence. 
Figure~\ref{fig:elbo_symmetry} isolates the optimization effect by tracking the ELBO with the rectification and its shift turned off. 
Both variants increase the objective monotonically, but the symmetry-less variant optimizes the ELBO along the orbits only through a series of inefficient ordinary block updates.

\textbf{Whitening.} After retuning on data of the same scale, whitening has little effect on recovery except for the Gaussian model in 5D. To test what it is designed for, we multiply each slice of each mode by a random factor $e^z$, $z\sim\mathcal{N}(0,1)$, and refit without retuning. Whitening mitigates the resulting loss of consensus for the Gaussian model in 3D, but provides no consistent benefit for the Laplace or hybrid models.

\subsection{Chemical-Family Analysis on a Real DEL Screen: PGK2}
\label{sec:real_del}

\textbf{Data and representation.} A DEL indexes each compound by its building blocks $\mathbf{i}=(i_1,\dots,i_D)$, one per synthesis cycle \citep{Goodnow:17}. Sequencing the barcodes retained in an affinity selection gives a read count $r_{\mathbf{i}}$. A chemical series can share building blocks in some cycles and vary in others, so a polycluster describes the series rather than just its highest-count compound.

The equilibrium relation $\Delta G_{\mathbf{i}}=-RT\ln K_{\mathbf{i}}$ motivates a structured count model: if reads are proportional to the concentration of bound complex \citep{Zhu:22}, then
\begin{align}
\label{eq:gibbs_linear}
\Delta G_{\mathbf{i}} \ &= \ c_1 \ln r_{\mathbf{i}} \ + \ c_{2, \mathbf{i}} \ .
\end{align}
If building blocks contribute approximately additively to the free energy, their effects on read counts are approximately multiplicative, conditional on abundance and assay effects:
\begin{align}
\label{eq:outer_product_reads}
r_{\mathbf{i}} \ &\propto \ \prod_{d=1}^D A_{d, i_d} \ .
\end{align}
To suppress the single-read background and limit the influence of very large counts, we transform the observed reads as
\begin{align}
\label{eq:log_scaling}
x_{\mathbf{i}} \ &= \ \ln\left(1 \ + \ \max(0,\, r_{\mathbf{i}} - 1)\right) \ ,
\end{align}
which equals $\ln r_{\mathbf{i}}$ above one read. 
We use the human phosphoglycerate kinase 2 (PGK2) affinity selection (with competitor and no-target controls) of the Baylor College of Medicine OpenDEL library, released through the DREAM $\times$ CACHE Target 2035 Challenge \citep{Target2035PGK2:26} and distributed via AIRCHECK \citep{Reza:26}.
The \textit{qDOS42\_2} library consists of $960$ Cycle-1 building blocks $\times$ $41$ scaffolds $\times$ $1{,}171$ capping groups. 
Roughly one million compounds were synthesized, but only $8{,}858$ have at least two reads in the selection against PGK2. 
 We fit only the PGK2 selection, using the fully variational Gaussian GTFN with $K=20$ and the uncentered coordinate-wise rectification configuration from the synthetic validation data ($\theta=6.5$). All three synthesis cycles are treated symmetrically, without singling out a latent mode. Because $>99.98\%$ of the grid is zero, we keep the scaffold-mode noise variance homoscedastic across the $41$ scaffolds so single-slice outliers are not absorbed into slice noise, and floor the Cycle-1 and capping variances at $5\%$ of their mode medians to prevent collapse on empty slices.

\begin{figure}[t!]
\centering
\includegraphics[width=\textwidth]{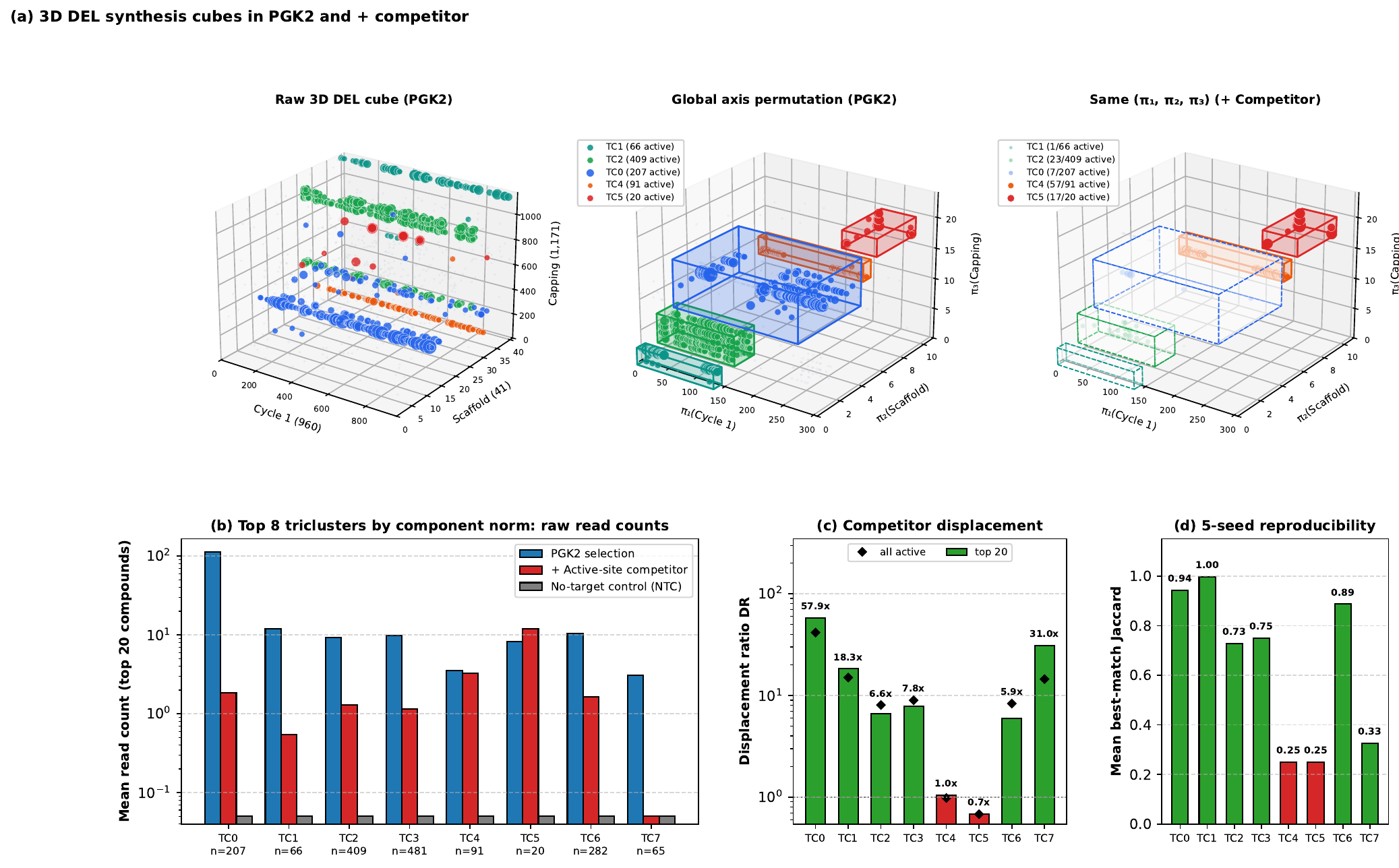}
\caption{Fully variational Gaussian GTFN on the PGK2 affinity selection ($K = 20$), 
with triclusters ordered by their component norm \eqref{eq:component_norm}. 
(a) Three-way synthesis-cube representation \citep{Goodnow:17} of compounds with $r_{\Bi}\ge 2$ along Cycle~1, Scaffold, and Capping (sphere size proportional to log read count): 
in raw catalog order (left), under a single global axis permutation revealing effective geometric rank and size of tricluster,
that become emptied under active-site competition (right, dashed outlines), or remain densely populated (\texttt{TC4} and \texttt{TC5}). 
(b) Mean raw read counts of the top 20 compounds (by PGK2 reads) in each of the eight leading triclusters across the three selections, labeled by total active compounds $n$. (c) Displacement ratio $\mathrm{DR}$ over the top 20 compounds (bars) and over all $n$ active compounds (diamonds). (d) Reproducibility across four additional initialization seeds (mean best-match compound-set Jaccard).}
\label{fig:pgk2_chemical}
\end{figure}

 For each active component $k$, the positive entries of its fitted factor vectors $\Bfrakm^{(d)}_k$ (column $k$ of the posterior mean or point-estimate matrix $\BM^{(d)}$) define a tricluster support $\mathcal{S}_k = S_{1k}\times S_{2k}\times S_{3k}$, with rank-one component $\TCal_k \equiv \Bfrakm^{(1)}_k \circ \Bfrakm^{(2)}_k \circ \Bfrakm^{(3)}_k$. Because CP components have no intrinsic order, we rank triclusters by the Frobenius norm
\begin{align}
\label{eq:component_norm}
\big\|\TCal_k\big\|_F = \big\|\Bfrakm^{(1)}_k\big\|_2\,\big\|\Bfrakm^{(2)}_k\big\|_2\,\big\|\Bfrakm^{(3)}_k\big\|_2~.
\end{align}
We choose \eqref{eq:component_norm} for three reasons. First, it is invariant under the CP scale transformations $\Bfrakm^{(d)}_k \mapsto c_{dk}\Bfrakm^{(d)}_k$ ($\prod_d c_{dk}=1$). 
Second, writing the reconstructed entry $\hat{x}_{\Bi,k} = m^{(1)}_{i_1 k}\,m^{(2)}_{i_2 k}\,m^{(3)}_{i_3 k}$ for $\Bi\in\mathcal{S}_k$ (and $0$ outside), 
the norm decomposes as a product of the support size and the average strength of the activity of the compounds,
\begin{align}
\big\|\TCal_k\big\|_F
= \sqrt{\sum_{\Bi\in\mathcal{S}_k} \hat{x}_{\Bi,k}^2}
= \sqrt{|\mathcal{S}_k|} \times
  \sqrt{\frac{1}{|\mathcal{S}_k|}\sum_{\Bi\in\mathcal{S}_k} \hat{x}_{\Bi,k}^2}~.
\end{align}
Triclusters with broad support and strong fitted signals are thus prioritized over narrow or weakly active ones. 

Two additional screening selections, not used during fitting, help interpret the ranked clusters. In the competitor selection, PGK2 is incubated with a high concentration of a known, untagged active-site inhibitor that blocks the catalytic pocket, so active-site binders are outcompeted and their read counts drop sharply, whereas non-specific or off-pocket binders remain unaffected; a no-target control (NTC), run on empty beads without PGK2, flags compounds retained by the assay support alone.
For each tricluster, we evaluate mean raw reads $\bar{r}$ across the three selections, and summarize the competitor response by the displacement ratio 
\begin{align}
\mathrm{DR}=\frac{\bar{r}_{\text{PGK2}}}{\bar{r}_{\text{comp}}+\epsilon}~,
\end{align}
with a pseudocount $\epsilon=0.1$ to avoid division by zero. 
Since the model is trained only on the PGK2 selection, we expect it to extract all enriched families, both active-site and non-specific. 
If the extracted building-block supports capture biochemically homogeneous series, 
$\mathrm{DR}$ should cleanly separate displaced from competitor-insensitive clusters, and the full-series $\mathrm{DR}$, including low-count compounds, which by themselves are indistinguishable from Poisson noise,
should agree with the top-$20$ $\mathrm{DR}$. Thus, we can quantify the biochemical homogeneity of the extracted series.
 Finally, we measure reproducibility across four additional initialization seeds by the mean best-match Jaccard similarity of each cluster's active compound set.

\textbf{Results.} In raw index order, enriched compounds involving non-adjacent building blocks appear scattered across the $960\times 41\times 1{,}171$ tensor (Fig.~\ref{fig:pgk2_chemical}a, left). Under a single global permutation $(\pi_1,\pi_2,\pi_3)$ of the three axes, the supports extracted by GTFN form compact subtensors of different geometries: nearly 1D lines varying mainly along one synthesis cycle (\texttt{TC1}, confined to a single scaffold $i_2=40$), 2D planes spanning several scaffolds at one main capping group (\texttt{TC0}, centered on $i_2=13$), and full 3D blocks varying across all three cycles (\texttt{TC2}, \texttt{TC3}, and \texttt{TC6} on $i_2\in\{27,28\}$; Fig.~\ref{fig:pgk2_chemical}a, middle).

Evaluating these supports on the held-out competitor screen separates them into two groups (Fig.~\ref{fig:pgk2_chemical}a, right, and Fig.~\ref{fig:pgk2_chemical}b--d). 
The four highest-norm clusters (\texttt{TC0}--\texttt{TC3}, along with \texttt{TC6}) lose over $94\%$ of their active compounds under competition and are reproducible across initializations (Jaccard $0.73$--$1.00$). 
Conversely, compounds whose counts persist or increase in the presence of the competitor are isolated into separate blocks (\texttt{TC4} and \texttt{TC5}, $\mathrm{DR}\le 1.0$) with low seed stability ($0.25$), 
rather than being merged into the displaced series. Across all clusters, the full-series $\mathrm{DR}$ matches the top-$20$ $\mathrm{DR}$ (diamonds vs.\ bars in Fig.~\ref{fig:pgk2_chemical}c), showing that low-count 
compounds included via shared building blocks follow the same competitor response as the strongest hits.
Thus, this simple experiment gives an idea of how GTFNs can be used to organize noisy read counts into candidate series for off-DNA resynthesis follow-up.

\section{Outlook}
\label{s:outlook}

We introduced Generalized Tensor Factor Networks, which unify bilinear and multilinear probabilistic factor models within a single variational EM framework with per-mode priors, separable noise, exact non-negativity constraints, and likelihood-preserving symmetry steps. 
Several directions remain open for future work. 
First, the formalism could be extended to decompose the target tensor into components of higher multilinear rank, as in Tucker and block-term decompositions, allowing for more flexible modeling of complex interactions \citep{Tucker:66, DeLathauwer:08}.
Second, GTFNs are linear models: while this allows exact derivations and efficient training and inference, it may limit their ability to capture the nonlinear interactions present in real-world data. 
Developing nonlinear generalizations of GTFNs, for instance along the lines of nonparametric Bayesian tensor models or deep latent-variable models, would be valuable for highly complex data and for tasks where generation and interpolation are key, while maintaining tractable inference and training \citep{Xu:12, Kingma:14, Sonderby:16}.
Finally, extending GTFNs to non-Gaussian likelihoods (e.g., Poisson or negative-binomial observation models via P\'olya--Gamma augmentation or variational lower bounds) 
would further broaden their applicability to large-scale experimental count data \citep{Chi:12, Zhou:12, Polson:13, Schein:15}.
We plan to address some of these questions in future work.

\appendix

\section{Tensor Products}
\label{app:tensor_products}

Here we review some common tensor products used throughout this work. We follow the convention of \cite{Kolda:09}.
\begin{itemize}
\item \emph{Outer product.} For vectors $\Bx^{(d)}\in\bbR^{N_d}$, $d=1,\dots,D$, the outer product $\Bx^{(1)}\circ\dots\circ\Bx^{(D)}\in\bbR^{N_1\times\dots\times N_D}$ is the order-$D$ tensor with entries
\begin{align}
\left(\Bx^{(1)}\circ\dots\circ\Bx^{(D)}\right)_{\Bi} = \prod_{d=1}^D x^{(d)}_{i_d}~.
\end{align}
For $D=2$ and $\Bx\in\bbR^I$, $\By\in\bbR^L$, $\Bx\circ\By=\Bx\By^\top\in\bbR^{I\times L}$, which is the product $\Bfrakh_k\circ\Bfrakw_k$ used in the matrix case.
\item \emph{Kronecker product.} For $\BX\in\bbR^{I\times J}$ and $\BY\in\bbR^{L\times M}$, $\BX\otimes\BY\in\bbR^{IL\times JM}$ is the block matrix with blocks $x_{ij}\BY\in\bbR^{L\times M}$, i.e.\
\begin{align}
\left(\BX\otimes\BY\right)_{(i,l),(j,m)} = x_{ij}\,y_{lm}~.
\end{align}
For vectors $\Bx\in\bbR^I$, $\By\in\bbR^L$, $\Bx\otimes\By\in\bbR^{IL}$ contains the same entries $x_iy_l$ as the outer product $\Bx\circ\By\in\bbR^{I\times L}$, arranged as a vector. For several factors $\BX^{(d)}\in\bbR^{I_d\times J_d}$, $\bigotimes_d\BX^{(d)}\in\bbR^{(\prod_d I_d)\times(\prod_d J_d)}$.
\item \emph{Khatri--Rao product.} For $\BX\in\bbR^{I\times K}$ and $\BY\in\bbR^{L\times K}$ with the same number of columns, $\BX\odot\BY\in\bbR^{IL\times K}$ is the columnwise Kronecker product,
\begin{align}
\BX\odot\BY = \left[\Bfrakx_{1}\otimes\Bfraky_{1},\dots,\Bfrakx_{K}\otimes\Bfraky_{K}\right]~, \qquad \left(\BX\odot\BY\right)_{(i,l),k} = x_{ik}\,y_{lk}~,
\end{align}
with columns $\Bfrakx_k\otimes\Bfraky_k\in\bbR^{IL}$. For several factors $\BX^{(d)}\in\bbR^{I_d\times K}$, $\bigodot_d\BX^{(d)}\in\bbR^{(\prod_d I_d)\times K}$; in particular $\BB^{(-d)}=\bigodot_{d'\neq d}\BA^{(d')}\in\bbR^{F_d\times K}$.
\item \emph{Hadamard product.} For $\BX,\BY\in\bbR^{I\times J}$, $\BX\ast\BY\in\bbR^{I\times J}$ is the elementwise product, $(\BX\ast\BY)_{ij}=x_{ij}y_{ij}$, and likewise for vectors, $\Bx,\By\in\bbR^K\Rightarrow\Bx\ast\By\in\bbR^K$.
\item \emph{Mode-$d$ product.} For a tensor $\XCal\in\bbR^{N_1\times\dots\times N_D}$ and a matrix $\BA\in\bbR^{J\times N_d}$, $\XCal\times_d\BA\in\bbR^{N_1\times\dots\times N_{d-1}\times J\times N_{d+1}\times\dots\times N_D}$ multiplies $\BA$ into the $d$-th index only,
\begin{align}
\left(\XCal\times_d\BA\right)_{i_1\dots i_{d-1}\,j\,i_{d+1}\dots i_D} = \sum_{i_d=1}^{N_d} a_{j i_d}\,x_{i_1\dots i_d\dots i_D}~,
\end{align}
i.e., $\BA$ acts on every mode-$d$ fiber. Products along different modes commute, while along the same mode $\XCal\times_d\BA\times_d\BB=\XCal\times_d(\BB\BA)$. For $D=2$, $\BX\times_1\BA\times_2\BB=\BA\BX\BB^\top$.
\end{itemize}
The first four products are associative, so $\bigotimes_d$, $\bigodot_d$ and $\mathop{\ast}_d$ over several factors are well defined. Two properties will be used repeatedly. First, a row of a Khatri--Rao product is the Hadamard product of the corresponding rows,
\begin{align}
\left(\BX\odot\BY\right)_{(i,l),:} = \Bx_i^\top\ast\By_l^\top\in\bbR^{1\times K}~,
\end{align}
where $\Bx_i^\top$ and $\By_l^\top$ denote the rows of $\BX$ and $\BY$. Second, for diagonal $\BPs_X\in\bbR^{I\times I}$ and $\BPs_Y\in\bbR^{L\times L}$,
\begin{align}
  \label{eq:khatri_rao_identity}
\left(\BX\odot\BY\right)^\top\left(\BPs_X\otimes\BPs_Y\right)^{-1}\left(\BX\odot\BY\right) = \left(\BX^\top\BPs_X^{-1}\BX\right)\ast\left(\BY^\top\BPs_Y^{-1}\BY\right)\in\bbR^{K\times K}~,
\end{align}
which follows from $\sum_{i,l}x_{ik}y_{lk}x_{ik'}y_{lk'}/(\psi_{X,i}\psi_{Y,l}) = \left(\sum_i x_{ik}x_{ik'}/\psi_{X,i}\right)\left(\sum_l y_{lk}y_{lk'}/\psi_{Y,l}\right)$.

\vskip 0.2in
\bibliography{gtfns}

\end{document}